\documentclass[pdflatex,sn-nature]{sn-jnl}

\usepackage{graphicx}
\usepackage{multirow}
\usepackage{amsmath,amssymb,amsfonts}
\usepackage{xcolor}
\usepackage{textcomp}
\usepackage{manyfoot}
\usepackage{booktabs}
\usepackage[section]{placeins}

\renewcommand{\addressfont}{\vskip3pt\normalfont\fontsize{9bp}{11.5bp}\selectfont\raggedcenter\setlength{\parskip}{2pt}}

\begin{document}

\title[]{CATAMI-aligned benchmark and vision-language foundation models for benthic image analysis}

\author[1,2]{\fnm{Bingqing} \sur{Zhang}}
\author[2]{\fnm{Yang} \sur{Li}}
\author[2]{\fnm{Brano} \sur{Kusy}}
\author[3]{\fnm{Russ} \sur{Babcock}}
\author[3]{\fnm{Andy} \sur{Steven}}
\author[3]{\fnm{Joey} \sur{Crosswell}}
\author[4,5]{\fnm{Sutinee} \sur{Sinutok}}
\author[4,5]{\fnm{Ponlachart} \sur{Chotikarn}}
\author[4,5]{\fnm{Mathinee} \sur{Yucharoen}}
\author[1]{\fnm{Xue} \sur{Li}}
\author[1]{\fnm{Sen} \sur{Wang}}
\author*[2,1]{\fnm{Jiajun} \sur{Liu}}\email{jiajun.liu@csiro.au}

\affil[1]{\orgdiv{School of Electrical Engineering and Computer Science}, \orgname{The University of Queensland}, \orgaddress{\city{Brisbane}, \state{QLD}, \postcode{4072}, \country{Australia}}}

\affil*[2]{\orgdiv{Technology}, \orgname{Commonwealth Scientific and Industrial Research Organisation (CSIRO)}, \orgaddress{\city{Pullenvale}, \state{QLD}, \postcode{4069}, \country{Australia}}}

\affil[3]{\orgdiv{Environment}, \orgname{Commonwealth Scientific and Industrial Research Organisation (CSIRO)}, \orgaddress{\city{Dutton Park}, \state{QLD}, \postcode{4102}, \country{Australia}}}

\affil[4]{\orgdiv{Faculty of Environmental Management}, \orgname{Prince of Songkla University}, \orgaddress{\city{Hat Yai}, \state{Songkhla}, \postcode{90110}, \country{Thailand}}}

\affil[5]{\orgdiv{Coastal Oceanography and Climate Change Research Center}, \orgname{Prince of Songkla University}, \orgaddress{\city{Hat Yai}, \state{Songkhla}, \postcode{90110}, \country{Thailand}}}

\abstract{Benthic surveys collect images faster than experts can annotate them. Closing this gap requires automated annotation under a shared taxonomy such as CATAMI (Collaborative and Automated Tools for Analysis of Marine Imagery), so that records remain comparable. Vision-language models are promising annotators because one model handles many survey tasks. However, these models lack CATAMI grounding, which public datasets cannot supply because of incompatible labels and missing reef-monitoring targets. Here, we introduce Benthic-VLBench, spanning six image-question tasks and 38,146 scene-isolated images from six sources. First, we align five public sources to CATAMI. Second, to add the missing targets, we contribute ReefVitals, expert annotations of coral disease, crown-of-thorns starfish and routine survey points. Fine-tuning four open-weight models on Benthic-VLBench yields BenthicSage. Prompting proprietary models with CATAMI labels cannot replace domain training: BenthicSage models outperform them by 14--51 percentage points on benthic cover, habitat and coral health at a fraction of the inference cost. Across unseen sites, BenthicSage closely tracks survey cover for most major benthic groups, whereas rare growth forms and small fauna remain challenging. These resources give monitoring programmes an extensible benchmark and open annotation models.}


\maketitle

\section{Introduction}\label{sec:intro}

Marine benthic ecosystems support coastal biodiversity and human livelihoods, but face accelerating pressure from ocean warming and local disturbances~\cite{ipcc2023ar6wg2,eddy2021reefs}. For example, models calibrated on 15,066 surveys estimated that 51\% and 15\% of the world's coral reefs experienced moderate or greater bleaching and mortality during 2014--2017~\cite{eakin2026bleaching}, reinforcing a pattern of recurrent mass bleaching~\cite{hughes2017global,hughes2018spatial}. Beyond coral reefs, temperate kelp forests and seagrass meadows have also declined across many regions~\cite{dunic2021seagrass,krumhansl2016kelp}. Alongside warming, crown-of-thorns starfish (COTS) outbreaks and coral diseases such as skeletal eroding band and brown band disease drive severe localized coral loss~\cite{death2012gbr,pratchett2017cots,vegathurber2025disease}. Benthic cover, habitat change and reef health are tracked as Essential Ocean Variables, the core measurements that global ocean observing systems use to assess change in marine ecosystems~\cite{miloslavich2018eov}. Monitoring programmes increasingly record them through imagery-based surveys, such as diver photo transects, towed cameras and autonomous underwater vehicles~\cite{cresswell2021towed,obura2019monitoring}. However, these surveys capture seafloor imagery far faster than marine scientists can annotate it~\cite{durden2016imaging,williams2019coralnet,tuia2022wildlife}. As a result, a widening backlog has opened between image collection and ecological reporting~\cite{lowe2025benthicnet}. Annotated survey images also provide field reference data for training and validating habitat maps~\cite{peng2026seagrass}. The backlog therefore delays the detection of benthic change and its attribution to natural or human causes.

Automated annotation offers a way to reduce this backlog. Computer-vision classifiers and detectors trained on public marine datasets have advanced rapidly for this purpose~\cite{beijbom2015coralnet,chen2021coralnet,gonzalezrivero2020ai,mahmood2019coral,villon2018fish,ditria2020fish,liu2021cots}. However, automated labels serve monitoring only when they stay comparable across surveys, regions and years~\cite{obura2019monitoring,howell2019smartarid}. Even manually annotated records are often not comparable. Programmes annotate images through random point counts and web annotation platforms~\cite{kohler2006cpce,beijbom2015coralnet,gomespereira2016annotation,langenkamper2017biigle}, but often with local label lists that prevent records from being merged across regions or years. To provide a shared vocabulary, the CATAMI (Collaborative and Automated Tools for Analysis of Marine Imagery) v1.4 scheme defines a hierarchy of 289 visually observable biota and substrate classes~\cite{althaus2015catami}. Developed as a national standard for Australian marine imagery, CATAMI classifies organisms by observable morphology and functional form. Because these traits are largely shared across reef systems, institutions can combine records across surveys and regions at whichever level of the hierarchy their question needs. Specifically, broad categories at the top levels support site-level benthic cover reporting, whereas finer levels track coral morphotypes, canopy algae and substrate changes. For automated annotation to produce such comparable records, models need to output standardized CATAMI label paths directly.

To our knowledge, no public marine dataset spans multiple monitoring tasks under CATAMI. Each collection was built for a distinct task, and most rely on dataset-specific label vocabularies. For instance, BenthicNet supplies CATAMI random point labels~\cite{lowe2025benthicnet}, whereas Coralscapes~\cite{sauder2025coralscapes} and DeepFish~\cite{saleh2020deepfish} supply reef segmentation masks and fish counts. Similarly, NOAA~\cite{noaa2022bleaching} and CoralVQA~\cite{han2025coralvqa} focus separately on coral bleaching patches and regional genus questions. Because label spaces differ across these sources, annotations cannot be pooled directly and single-dataset models do not transfer across monitoring tasks. Beyond label fragmentation, two further data limitations hinder ecological evaluation. First, public datasets cover healthy, bleached and dead corals under random-point or patch protocols, omitting coral diseases and COTS feeding scars. They also omit routine expert point annotations where marine scientists select diverse benthic taxa across each image. Second, several official benchmark splits share survey sites or video sequences between training and test sets. As a result, spatial and temporal overlap allows models to memorize local backgrounds rather than generalize to unseen benthic habitats~\cite{roberts2017cv,beery2018terra,kapoor2023leakage}.

\begin{figure}[!tbp]
\centering
\includegraphics[width=0.98\textwidth]{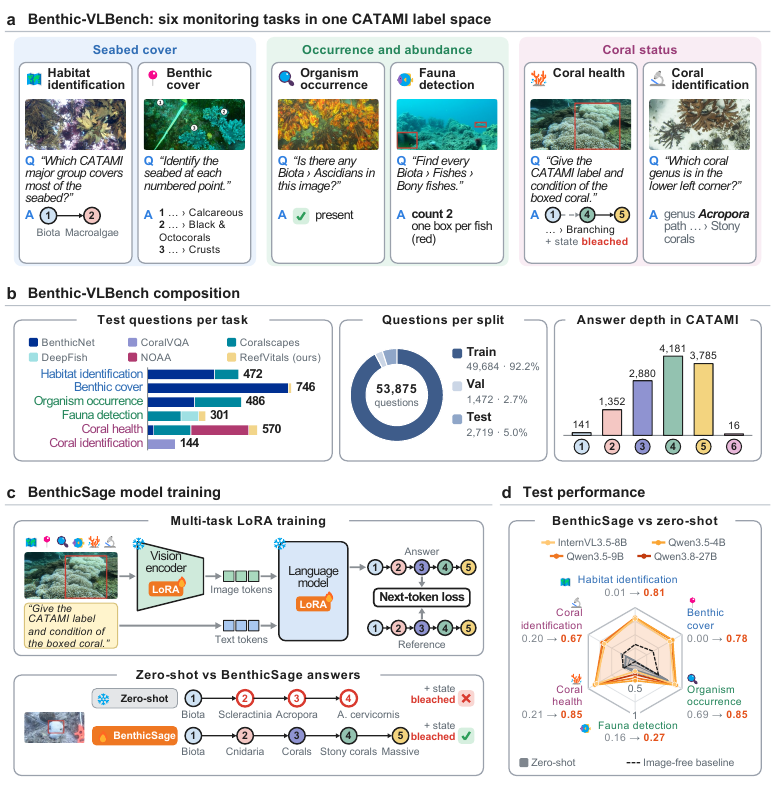}
\caption{Overview of Benthic-VLBench and BenthicSage across six monitoring tasks. \textbf{a}, Example question and reference answer for each task. Background shading and colours denote three monitoring themes, and numbered nodes trace CATAMI label paths from level~1 to finer taxa. \textbf{b}, Distribution of test questions by image source, total questions by split and the CATAMI depth of every test answer, counting each benthic cover point. \textbf{c}, Training and inference overview. In the training schematic, a multi-question request passes through a vision-language model with frozen pretrained weights (snowflakes) and trained low-rank adapters (LoRA, flames). The example output compares Qwen3.5-9B under plain zero-shot prompting without the CATAMI label list against its trained BenthicSage counterpart on one test question, marking non-CATAMI nodes in red. \textbf{d}, Test scores of the four BenthicSage models and their untuned zero-shot bases on one primary metric per task (Methods). Shaded areas show four-model means, printed under each task as zero-shot then trained, and the dashed line marks the stronger image-free baseline. Source data are provided as a Source Data file.}
\label{fig:dataset-overview}
\end{figure}

To move beyond fragmented single-task pipelines, vision-language foundation models (VLMs) offer a single language interface for classification, detection, counting and visual question answering~\cite{bommasani2021foundation,radford2021clip,alayrac2022flamingo,li2023blip2,liu2023llava,qwen2026qwen35,qwen2026qwen38,wang2025internvl35}. Domain-adapted models have demonstrated visual transfer on species recognition and open-ended marine dialogue~\cite{stevens2024bioclip,gabeff2024wildclip,zheng2023marinegpt,han2025coralvqa}, and prompt-based in-context learning has shown promise in specialized scientific imaging~\cite{ferber2024icl}. However, three open challenges block direct adoption in routine benthic monitoring. First, no scene-isolated multi-task benchmark unifies public marine datasets and field-collected disease or outbreak imagery under CATAMI. Second, general-purpose open-weight and proprietary VLMs lack CATAMI grounding. Consequently, it remains unclear whether prompting them with CATAMI labels and examples yields accurate survey annotations. Third, it is unknown how compact open-weight models compare with larger backbones, single-task models and proprietary models after CATAMI training. In turn, it remains untested whether their point predictions aggregate into accurate site-level benthic cover.

Here, we address these three challenges with a unified benchmark, an expert-annotated field collection and a family of CATAMI-grounded vision-language foundation models (Fig.~\ref{fig:dataset-overview}). First, we introduce Benthic-VLBench, uniting five public datasets and our ReefVitals collection under CATAMI v1.4 across six image-question tasks, three monitoring themes and 38,146 scene-isolated images (Fig.~\ref{fig:dataset-overview}a, b). ReefVitals supplies targets absent from public sources: crown-of-thorns starfish survey videos with feeding scars, coral disease close-ups and routine expert point annotations. Seabed cover supports cover reporting and habitat-change tracking, occurrence and abundance supports fish counts and COTS outbreak surveys, and coral status supports bleaching and disease surveys. As a benchmark, Benthic-VLBench fixes these splits, reference answers, task metrics, baselines and one evaluation protocol so that models are compared on equal terms. Second, we test whether prompting off-the-shelf open-weight and proprietary models with CATAMI labels and text examples can replace domain training. Third, we fine-tune four open-weight backbones across model families and scales to build BenthicSage (Fig.~\ref{fig:dataset-overview}c, d), comparing compact models against a larger backbone, single-task models, proprietary models and image-free baselines.

Across these evaluations, prompting with CATAMI labels removes most formatting errors, but proprietary models trail BenthicSage by 14--51 percentage points on benthic cover, habitat identification and coral health. Compact 4B and 9B BenthicSage models perform comparably to a 27B model, and one jointly trained 4B model performs comparably to six single-task models. Even under conservative cloud GPU estimates, their inference costs are 20--120 times lower than proprietary models. Aggregated across 364 unseen test sites, their point predictions closely track reference cover in seven of eight prevalent CATAMI major groups. Remaining errors concentrate on rare growth forms, small or crowded fauna, pale bleached corals and routine expert point annotation of growth forms. Drawing primarily on Australian tropical and temperate reefs alongside global public surveys, Benthic-VLBench and BenthicSage provide marine monitoring programmes with an extensible benchmark and open-weight models to turn seafloor imagery directly into comparable ecological records.

\section{Results}\label{sec:results}

\subsection{Benthic-VLBench and evaluation settings}\label{sec:r-dataset}

Benthic-VLBench unifies six underwater image collections under the CATAMI v1.4 taxonomic hierarchy~\cite{althaus2015catami} across six monitoring tasks (Fig.~\ref{fig:dataset-overview}a and Supplementary Table~1). Five sources are public datasets: BenthicNet~\cite{lowe2025benthicnet}, CoralVQA~\cite{han2025coralvqa}, Coralscapes~\cite{sauder2025coralscapes}, DeepFish~\cite{saleh2020deepfish} and the NOAA coral bleaching collection~\cite{noaa2022bleaching}. Our ReefVitals collection adds survey videos of crown-of-thorns starfish (COTS), close-up photographs of coral disease and routine expert point annotations. The six tasks span three ocean monitoring themes~\cite{miloslavich2018eov}. Seabed cover pairs whole-image habitat identification with benthic cover at numbered points. Occurrence and abundance includes binary organism occurrence and fauna detection, where models localize and count target animals. Coral status covers both coral health and region-based coral identification by genus. Together, the benchmark contains 38,146 unique images and 53,875 task questions across the training, validation and test splits (Fig.~\ref{fig:dataset-overview}b and Supplementary Fig.~1). Every survey site, video or sampling date stays within a single split. Test scores therefore reflect generalization to unseen sites (see Methods).

Building Benthic-VLBench involved more than merging the source files. Source label vocabularies were reconciled with CATAMI v1.4, and unusable images and unreliable questions were removed. Scenes shared across the original splits were reassigned so that each appears in one split only. Class caps and balanced question sampling then limited long-tail imbalance and shortcuts from question wording (Supplementary Table~2 and Supplementary Methods).

\begin{figure}[!tbp]
\centering
\includegraphics[width=\textwidth]{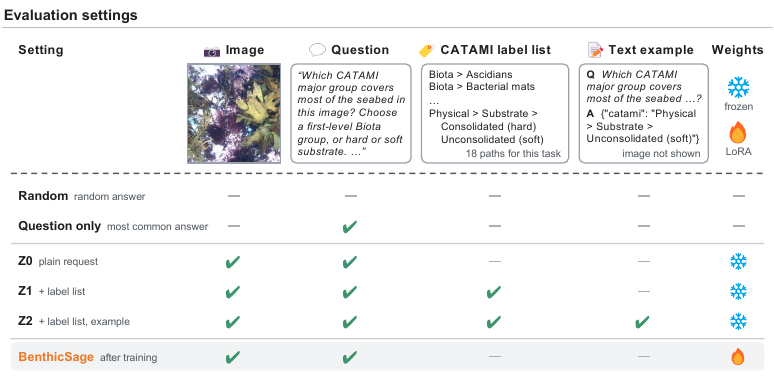}
\caption{Evaluation settings and input configurations. The schematic above the dashed line shows four candidate inputs for one habitat identification request (shortened with ellipses) and two weight states: frozen pretrained weights (snowflake) and weights adapted by low-rank adaptation (LoRA, flame). The matrix beneath marks the inputs received by each setting. Both baselines rely only on the training split without image input. The Random baseline samples one training answer uniformly at random, and Question only returns the most frequent training answer given the question cues. The frozen-weight zero-shot settings comprise plain prompts (Z0), prompts with valid CATAMI label paths (Z1), and Z1 plus one text-only training example per task without its image (Z2). BenthicSage models receive only the Z0 prompt after LoRA training. Full prompts are provided in Supplementary Methods (Evaluation settings and prompts).}\label{fig:settings}
\end{figure}

To separate CATAMI naming from visual recognition, we evaluated four open-weight models, three proprietary models and two image-free baselines across six settings (Fig.~\ref{fig:settings}). The four open-weight models are InternVL3.5-8B~\cite{wang2025internvl35}, Qwen3.5-4B and Qwen3.5-9B~\cite{qwen2026qwen35}, and the larger Qwen3.8-27B~\cite{qwen2026qwen38}. Training these four models on the Benthic-VLBench training split with one shared low-rank adaptation (LoRA) configuration~\cite{hu2022lora} yields our CATAMI-grounded model family, BenthicSage (Fig.~\ref{fig:dataset-overview}c, d). We also evaluated three proprietary models with frozen weights: Gemini 4 Hydrogen, GPT-6.2 Sol and Claude Sonnet 5.5. Two baselines rely solely on the training split without image input. The Random baseline samples a training answer uniformly at random, and Question only returns the most frequent training answer for that question type. Under frozen weights, Z0 sends only the plain task question, Z1 adds the valid CATAMI label paths, and Z2 adds one text example per task to Z1. Trained BenthicSage models receive only the plain Z0 prompt at inference time. Each task uses two metrics covering classification accuracy or localization and count error, and any missing or non-CATAMI output counts as wrong (see Methods). Confidence intervals and two-sided $P$ values come from 10,000 paired bootstrap resamples with Holm adjustment within each comparison family.

\subsection{Overall zero-shot and trained performance}\label{sec:r-overall}

\begin{figure}[!tbp]
\centering
\includegraphics[width=\textwidth]{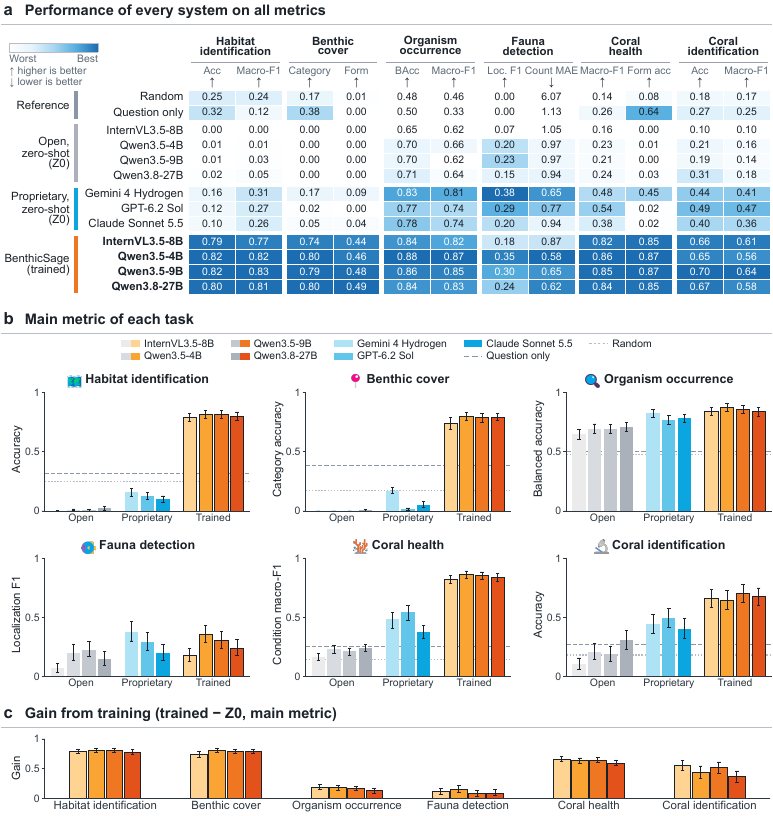}
\caption{Zero-shot and trained test performance on Benthic-VLBench across six monitoring tasks. \textbf{a}, Both metrics per task under the settings of Fig.~\ref{fig:settings}, comparing two image-free baselines, four open-weight and three proprietary models without the CATAMI label list (Z0), and four BenthicSage models. Column shading spans from worst to best model per column and is reversed for count mean absolute error (MAE), where smaller values are better ($\downarrow$). Baseline rows scoring below the worst model remain unshaded. Acc denotes accuracy, BAcc denotes balanced accuracy, Category and Form denote benthic cover accuracy for categories ($\mathrm{Acc}_{\mathrm{major}}$) and growth forms ($\mathrm{Acc}_{\mathrm{fine}}$), Form acc denotes coral health growth-form accuracy ($\mathrm{Acc}_{\mathrm{form}}$), and Macro-F1 and Loc.~F1 denote macro-averaged F1 ($\mathrm{F1}_{\mathrm{macro}}$) and localization F1 ($\mathrm{F1}_{\mathrm{loc}}$). \textbf{b}, Primary metric per task for open-weight zero-shot (Open), proprietary zero-shot (Proprietary) and trained BenthicSage models. Error bars show 95\% bootstrap intervals, and dotted and dashed lines mark the random and question-only baselines. \textbf{c}, Paired training gain (trained minus Z0) on each primary metric for the four open-weight models, with 95\% paired intervals. All 24 gains reach $P \le 0.011$, the bootstrap resolution floor for 10,000 resamples after Holm adjustment across all 56 primary and secondary metrics in the training family. Intervals and two-sided $P$ values come from 10,000 paired bootstrap resamples of survey sites for benthic cover ($n = 309$ sites) and of images for all other tasks ($n = 1{,}379$ test images). Source data are provided as a Source Data file.}\label{fig:overall-results}
\end{figure}

Without the CATAMI label list (Z0), neither open-weight nor proprietary models reliably produce valid CATAMI paths (Fig.~\ref{fig:overall-results}a, b). On the three tasks requiring exact CATAMI paths (habitat identification, benthic cover and coral health growth form), untuned open-weight models score near zero and fall below the image-free question-only baseline. Instead of using CATAMI terms, they generate informal phrases such as hard substrate or output raw coordinates in place of point labels. Proprietary models follow the requested output format and score much higher on organism occurrence, fauna detection and coral identification, which do not require CATAMI paths. However, they also score poorly on benthic cover (0.02--0.17 category cover accuracy) and habitat identification, because most predicted paths are not valid CATAMI labels.

Training on Benthic-VLBench nearly eliminates these formatting errors (Supplementary Table~11) and improves all four open-weight models on every task and metric (Fig.~\ref{fig:overall-results}c, all 56 paired comparisons, Holm-adjusted $P \le 0.011$). Every BenthicSage model also exceeds the question-only baseline on every metric (Holm-adjusted $P \le 0.011$). Their predictions therefore draw on visual evidence rather than text priors alone. After training, BenthicSage models reach about 0.80 accuracy on habitat identification and category cover, and exceed 0.82 on organism occurrence and coral health (Fig.~\ref{fig:overall-results}a, b). Accuracy reaches nearly 0.50 across the 30 growth-form classes of benthic cover and 0.65--0.70 on coral genus identification. Fauna detection shows the smallest gain (0.18--0.35 localization F1), roughly matching the strongest untuned proprietary model.

Comparing the four BenthicSage models shows no detectable accuracy gain from larger scale, whereas model family affects spatial tasks (Fig.~\ref{fig:overall-results}a, b). Across all 84 pairwise comparisons among the four trained models, 71 show no detectable difference after Holm adjustment ($P \ge 0.05$). Within the Qwen3.5 family, the 4B and 9B models yield nearly identical scores on every task. Scaling up to Qwen3.8-27B brings no advantage on classification tasks and lowers fauna detection F1 compared with Qwen3.5-4B (0.24 vs 0.35, Holm-adjusted $P = 0.017$). Between families of similar size, InternVL3.5-8B performs comparably to the Qwen models on habitat identification, organism occurrence and coral identification. However, it trails Qwen3.5-4B and Qwen3.5-9B on benthic cover and fauna detection (Holm-adjusted $P \le 0.030$), and trails Qwen3.5-4B on coral health ($P = 0.030$).

\subsection{From point predictions to survey-level monitoring}\label{sec:r-monitoring}

\begin{figure}[!tbp]
\centering
\includegraphics[width=0.96\textwidth]{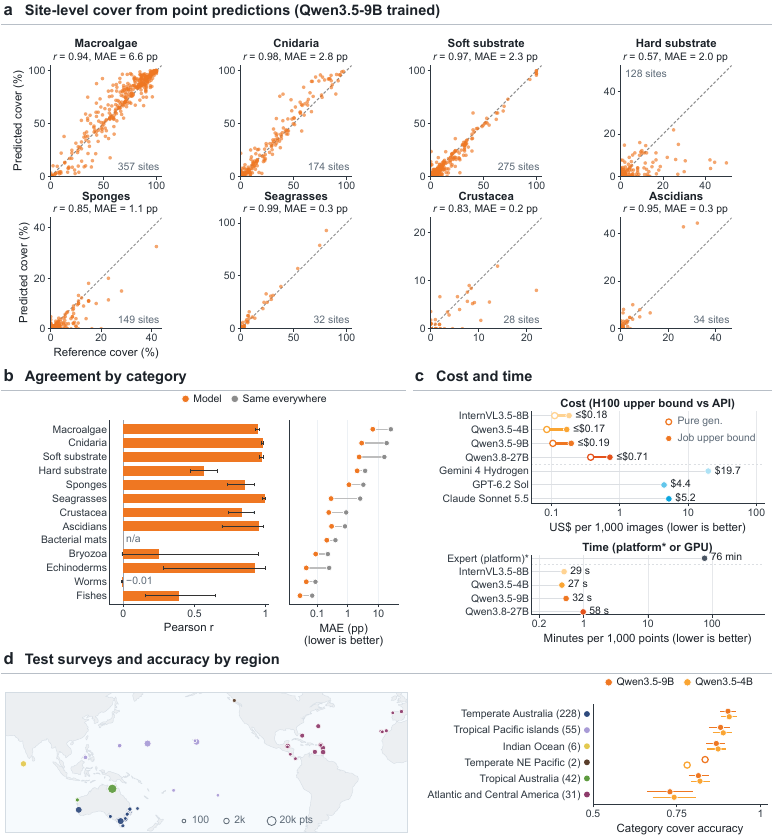}
\caption{Site-level benthic cover aggregation, inference efficiency and regional performance. \textbf{a}, Reference versus predicted cover for the eight prevalent CATAMI major groups at all 364 test sites for trained Qwen3.5-9B, using all test points rather than the class-balanced sample in Fig.~\ref{fig:overall-results}. Each panel reports Pearson $r$, mean absolute error (MAE) in percentage points (pp) and the number of sites where each major group occurs, with dashed lines marking equality. \textbf{b}, Site-level Pearson $r$ with 95\% intervals from 10,000 site-bootstrap resamples, where n/a denotes zero predicted variance for bacterial mats. The companion MAE panel (log scale) compares trained Qwen3.5-9B (orange) against predicting the constant dataset mean at every site (grey). \textbf{c}, Inference cost per 1,000 images (log scale) for trained models running unquantized 16-bit weights at the median United States on-demand cloud rate (US\$4.40 per NVIDIA H100 graphics processing unit (GPU) hour), showing pure generation time (open circles) and full Slurm job wall-clock time as a conservative upper bound (filled circles), alongside proprietary model (Z0) application programming interface (API) bills. The companion panel compares annotation time per 1,000 points (log scale) between our marine scientists on the annotation platform (117 images, 15,078 points) and all four trained models. *Expert time includes image review and point placement, whereas model time covers inference only. \textbf{d}, Geographic distribution of test surveys (dot area proportional to point count) and category cover accuracy with 95\% site-bootstrap intervals for trained Qwen3.5-9B and Qwen3.5-4B. Parentheses give site counts, and open markers without intervals denote fewer than five sites. Source data are provided as a Source Data file.}\label{fig:monitoring}
\end{figure}

In benthic field surveys, scientists estimate site-level percentage cover for each major group from point annotations. We therefore averaged BenthicSage point predictions within each test site. Across seven of the eight prevalent CATAMI major groups evaluated at the site level, predicted cover closely matches survey records ($r = 0.83\text{--}0.99$ for Qwen3.5-9B, Fig.~\ref{fig:monitoring}a). Mean absolute error stays below 7 percentage points and is much smaller than that of predicting the dataset mean at every site (Fig.~\ref{fig:monitoring}b). Agreement drops for hard substrate ($r = 0.57$), and rare major groups such as bacterial mats, bryozoans and worms have too few points for reliable site-level estimates (Fig.~\ref{fig:monitoring}b).

Compact BenthicSage models also reduce inference cost and manual annotation time (Fig.~\ref{fig:monitoring}c). Under conservative cloud H100 estimates using unquantized 16-bit Slurm jobs (median US on-demand rate of US\$4.40 per GPU hour), processing 1,000 images with our 4B, 8B or 9B models costs at most US\$0.17--0.19, and pure generation takes US\$0.08--0.11. Proprietary application programming interfaces (APIs) cost at least 20 to 120 times more for the same imagery. Routine deployment using quantized weights, persistent serving or lower-cost local GPUs could further reduce open-weight costs. For inference speed, these models label 1,000 given points in roughly 30~s, whereas our marine scientists required about 76~min on the annotation platform. Models run more than 100 times faster, although manual annotation also includes placing the points on each image.

Across the six ocean regions in the test set, category cover accuracy stays above 0.72 in every region. By contrast, growth-form accuracy depends strongly on how well regional benthic taxa are represented in training (Fig.~\ref{fig:monitoring}d). Trained Qwen3.5-9B scores highest in Temperate Australia (0.90 category, 0.80 growth form) and lowest in the Atlantic and Central America (0.73 category, 0.18 growth form). This gap likely reflects training coverage, because Temperate Australia supplies most training images whereas Caribbean morphotypes have far fewer examples. Across the 10 test sites from surveys absent from training, trained Qwen3.5-9B reaches 0.94 category cover accuracy and 0.81 growth-form accuracy, compared with 0.85 and 0.58 across the 354 unseen sites from surveys present in training.

\subsection{Prompting with CATAMI labels and data scaling}\label{sec:r-labels-data}

\begin{figure}[!tbp]
\centering
\includegraphics[width=\textwidth]{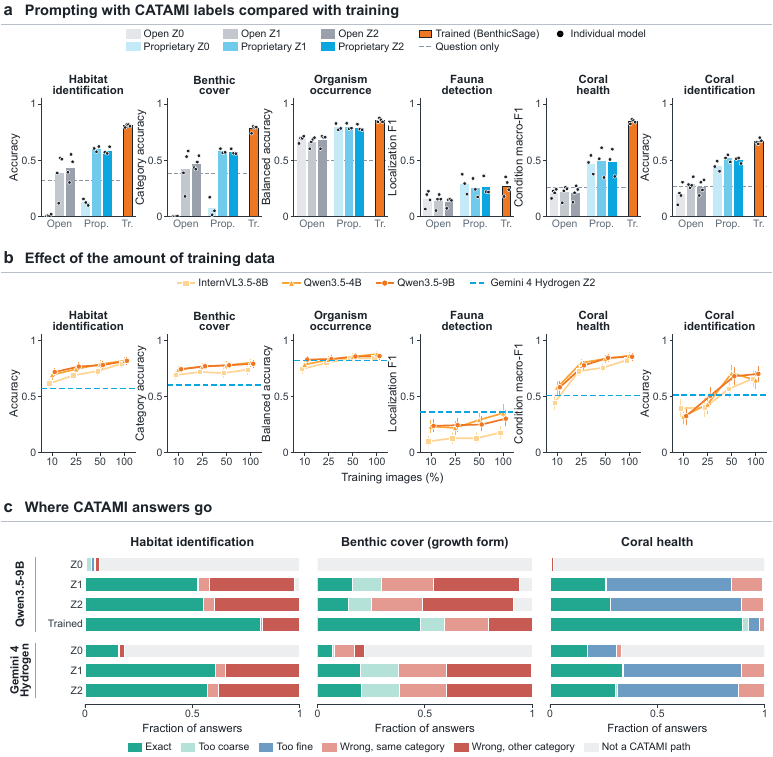}
\caption{Effect of CATAMI label prompting versus domain-specific training and training set size. \textbf{a}, Primary metric per task with plain prompts (Z0), the CATAMI label list (Z1), and the list plus one text example per task (Z2), compared with trained BenthicSage models. Bars show means for open-weight ($n = 4$, grey), proprietary ($n = 3$, blue) and trained models ($n = 4$, orange). Dots mark single models ordered as InternVL3.5-8B, Qwen3.5-4B, Qwen3.5-9B and Qwen3.8-27B (open-weight), and Gemini 4 Hydrogen, GPT-6.2 Sol and Claude Sonnet 5.5 (proprietary). The dashed line marks the question-only baseline (0 for fauna detection localization F1). \textbf{b}, Primary metric after training three open-weight models (InternVL3.5-8B, Qwen3.5-4B and Qwen3.5-9B) on 10\%, 25\%, 50\% and 100\% of the training images, with 95\% bootstrap intervals as in Fig.~\ref{fig:overall-results}. The dashed blue line marks Gemini 4 Hydrogen Z2, the strongest proprietary model overall. \textbf{c}, Outcome breakdown of predicted CATAMI paths for Qwen3.5-9B across all settings and Gemini 4 Hydrogen under Z0, Z1 and Z2 on the three CATAMI-path tasks. A path is too coarse when it stops above the reference and too fine when it extends below it. Source data are provided as a Source Data file.}\label{fig:labels-and-data}
\end{figure}

We next asked whether prompting with CATAMI labels alone can replace domain-specific training. Supplying untuned models with valid CATAMI label paths (Z1) and one text example (Z2) removes most naming errors, but does not close the gap to domain-specific training on benthic images (Fig.~\ref{fig:labels-and-data}a). Across all seven untuned models, moving from Z0 to Z2 raises every metric on benthic cover, habitat identification and coral growth form (all 49 paired comparisons, Holm-adjusted $P \le 0.031$). By contrast, tasks that do not require CATAMI paths remain mostly unchanged, and four model-metric pairs drop under Z2 (Holm-adjusted $P \le 0.031$). Even under Z2, all four untuned open-weight models stay behind their trained BenthicSage counterparts on every metric (Holm-adjusted $P \le 0.031$). Proprietary Z2 models approach BenthicSage on organism occurrence, coral genus identification and fauna detection. However, on benthic cover accuracy, habitat identification and coral health, all three proprietary Z2 models remain behind all four BenthicSage models across all 72 comparisons (by 0.14--0.51, Holm-adjusted $P \le 0.038$).

Inspecting where predicted CATAMI paths land explains why a label list alone falls short (Fig.~\ref{fig:labels-and-data}c). Adding the label list eliminates almost all invalid paths, shifting errors from formatting failures to visual misclassification and mismatched hierarchy levels. On benthic cover growth forms under Z2, nearly four-fifths of points from Qwen3.5-9B and Gemini 4 Hydrogen fall into the wrong taxon or stop at a coarser level. Exact matches therefore stay at 14--21\%, compared with 48\% after training. On coral health under Z1 and Z2, more than half of predicted paths from both models go deeper than the reference label supports. By contrast, 90\% of trained Qwen3.5-9B answers match the exact taxonomic depth.

Training open-weight models on smaller image subsets shows steady gains as training set size increases (Fig.~\ref{fig:labels-and-data}b). With just 10\% of the training images, Qwen3.5-4B and Qwen3.5-9B already outperform Gemini 4 Hydrogen Z2 on benthic cover, habitat identification and coral health. Broad tasks such as habitat identification, category cover and organism occurrence approach a plateau at 50\% of the training set. Benthic cover growth forms, coral genus identification and fauna detection keep improving up to 100\%, indicating that additional labelled imagery should further lift fine-grained tasks.

\subsection{Error analysis and remaining bottlenecks}\label{sec:r-hard}

\begin{figure}[!tbp]
\centering
\includegraphics[width=\textwidth]{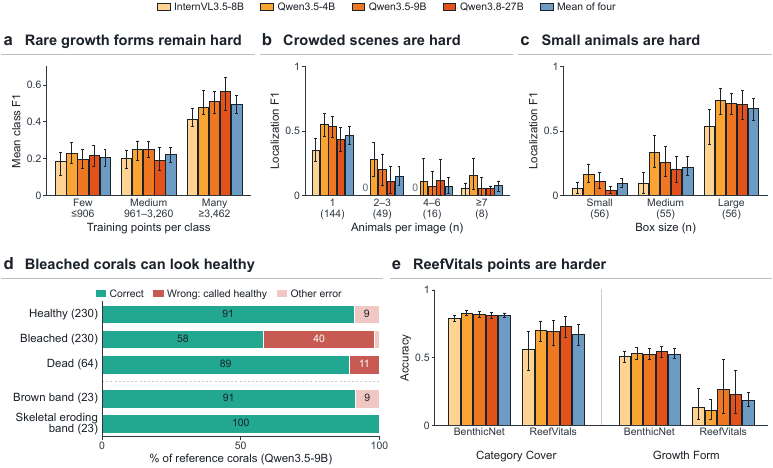}
\caption{Error breakdowns and remaining bottlenecks for BenthicSage. In \textbf{a}--\textbf{c} and \textbf{e}, bars show the four trained models and their joint mean with 95\% intervals from 10,000 bootstrap resamples. \textbf{a}, Mean F1 across the 30 growth-form classes of benthic cover, split into three equal tiers of ten by training point count. Each class carries equal weight (per-class scores in Supplementary Fig.~2), and intervals resample sites. \textbf{b}, \textbf{c}, Fauna detection localization F1 ($\mathrm{F1}_{\mathrm{loc}}$) stratified by reference animal count per image (\textbf{b}) and by tertiles of reference box area for box-localization questions (\textbf{c}). Parentheses give test question counts, and intervals resample images. \textbf{d}, Confusion distribution of coral health predictions for trained Qwen3.5-9B across reference states, with test question counts in parentheses. The two coral diseases below the dashed line appear in close-up photographs only. \textbf{e}, Category cover and growth-form accuracy on BenthicNet (728 images, 8,054 points) versus ReefVitals expert point annotations (18 images, 2,328 points), with intervals resampling images. Source data are provided as a Source Data file.}\label{fig:hard-cases}
\end{figure}

Error breakdowns across the BenthicSage models identify four main limitations. Rare growth forms remain much harder than common ones (Fig.~\ref{fig:hard-cases}a). Splitting the 30 growth-form classes into three equal tiers by training point count shows mean F1 near 0.21 in the two rarer tiers versus 0.49 in the ten most common classes. Trained Qwen3.5-9B scores zero F1 on nine rare classes that each have fewer than 85 test points (Supplementary Fig.~2).

In fauna detection, accuracy drops sharply when multiple animals co-occur in one frame or when targets are small (Fig.~\ref{fig:hard-cases}b, c). Across the four trained models, mean localization F1 falls from 0.47 on single individuals to 0.08 on frames with four to six animals. Across the three box-size tertiles, mean F1 drops from 0.67 on large targets to 0.09 on small ones. Under Z2, Gemini 4 Hydrogen exceeds the four-model mean in every count and size bin, although it does not outperform every individual model (Supplementary Fig.~3b, c). Accuracy also declines on finer taxa in organism occurrence (Supplementary Fig.~3a) and on rarer coral genera such as \textit{Acropora} and \textit{Siderastrea} compared with common \textit{Porites} (Supplementary Fig.~3d).

Two further limitations appear in coral health and routine expert point annotation (Fig.~\ref{fig:hard-cases}d, e). In coral health, trained Qwen3.5-9B correctly identifies at least 89\% of healthy corals, dead corals and close-up disease cases. However, all four trained models misclassify roughly two-fifths of bleached corals as healthy, mostly on pale or partly bleached colonies (Fig.~\ref{fig:hard-cases}d). On benthic cover, we also compared BenthicNet with ReefVitals images annotated by our marine scientists during routine expert point annotation (Fig.~\ref{fig:hard-cases}e). Category cover accuracy drops moderately from BenthicNet to ReefVitals (mean 0.81 vs 0.67), whereas growth-form accuracy drops sharply from 0.53 to 0.19. On these ReefVitals points, Gemini 4 Hydrogen Z2 no longer trails BenthicSage (0.28 growth-form accuracy, Supplementary Fig.~3e), and all three proprietary Z2 models stay within a low 0.28--0.35 range. Expert point annotation of growth forms therefore remains difficult for all tested models.

\subsection{Qualitative case studies across tasks}\label{sec:r-cases}

\begin{figure}[!tbp]
\centering
\includegraphics[width=\textwidth]{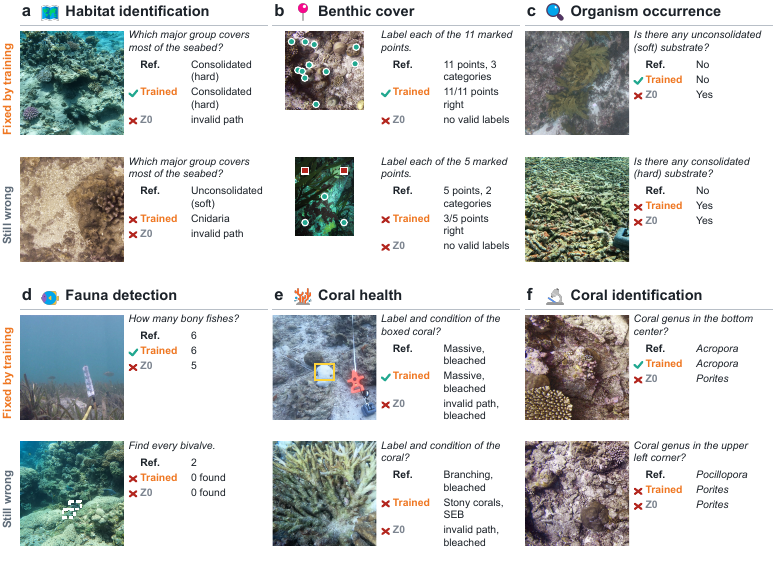}
\caption{Representative test cases across all six monitoring tasks (\textbf{a}--\textbf{f}). For each task, the first case is answered correctly by trained Qwen3.5-9B but missed under plain zero-shot prompting (Z0). The second case is answered incorrectly in both settings. Prompts are shortened for display. In \textbf{b}, teal circles mark points with correct category predictions and red squares mark errors, with category cover accuracy printed on each panel. A benthic cover case is marked correct only when every point matches in both category and growth form. Yellow boxes mark queried corals (\textbf{e}), and dashed boxes mark reference individuals in localization questions (\textbf{d}, second case). Skeletal eroding band (SEB) is shown as SEB in \textbf{e}.}\label{fig:case-studies}
\end{figure}

Examples from all six tasks illustrate what Qwen3.5-9B acquires through training and where visual ambiguity causes errors (Fig.~\ref{fig:case-studies}). In the first case of each task, training resolves both naming and visual errors observed under Z0. On habitat identification, the trained model replaces the informal phrase Hard substrate with the valid CATAMI label Consolidated (hard) on bare rock (Fig.~\ref{fig:case-studies}a). On benthic cover, it labels all 11 points across corals, red algae and sand where Z0 outputs raw coordinates (Fig.~\ref{fig:case-studies}b). On occurrence and abundance, it rules out soft substrate on kelp-covered rock (Fig.~\ref{fig:case-studies}c) and counts all six fish over seagrass (Fig.~\ref{fig:case-studies}d). On coral health, it pairs a valid stony coral path with the bleached condition instead of returning the species name \textit{Acropora cervicornis} (Fig.~\ref{fig:case-studies}e). On coral identification, it separates \textit{Acropora} from \textit{Porites} (Fig.~\ref{fig:case-studies}f).

The second case of each task illustrates persistent errors that mirror the patterns in Fig.~\ref{fig:hard-cases}. On a sandy seafloor with one large coral colony, the model focuses on the coral and predicts Cnidaria instead of the dominant soft substrate (Fig.~\ref{fig:case-studies}a). On a temperate reef, it confuses an ascidian and fine algae with kelp and sponge (Fig.~\ref{fig:case-studies}b). Elsewhere, loose coral rubble is misclassified as hard rock (Fig.~\ref{fig:case-studies}c), and two small cryptic bivalves are missed (Fig.~\ref{fig:case-studies}d). In coral health, a partly bleached coral is misclassified as skeletal eroding band (Fig.~\ref{fig:case-studies}e). In coral identification, \textit{Pocillopora} near the image edge is misclassified as the more common genus \textit{Porites} (Fig.~\ref{fig:case-studies}f).

\subsection{Multi-task training and stability analyses}\label{sec:r-seeds}

A single Qwen3.5-4B model trained jointly on all six tasks performs comparably to six separate single-task models (Supplementary Fig.~4a). Across the 14 paired metric comparisons, 13 show no detectable difference after Holm adjustment ($P \ge 0.094$). Habitat identification accuracy is higher for the unified model (0.82 vs 0.78, Holm-adjusted $P = 0.014$). Combining all six tasks in one CATAMI-grounded model therefore shows no detectable accuracy loss and simplifies deployment.

Results also remain stable across repeated training runs and minor prompt changes. Retraining Qwen3.5-4B with three random seeds changes 12 of the 14 test metrics by 0.03 or less, with wider spread only on coral identification macro-F1 (0.08) and fauna detection count MAE (0.06, Supplementary Fig.~4b). Grouping questions from the same image into one request keeps scores within 0.02 of single-question inference on four tasks and modestly lifts organism occurrence by 0.04--0.07 (Supplementary Fig.~4c). On the validation set, reverting the test prompt phrase CATAMI label path to the training phrase label path shifts scores by at most 0.042 across the four trained models.

\section{Discussion}\label{sec:discussion}

Benthic-VLBench and BenthicSage show that one compact open-weight vision-language model can produce standardized CATAMI outputs across six monitoring tasks. For routine seabed surveys, this unified interface turns raw imagery directly into analysis-ready CATAMI records. The same model reads several monitoring variables from one image set, including benthic cover, coral condition and the occurrence and abundance of associated fauna. This shared output can feed assessments that combine habitat composition, associated biota and condition indicators such as bleaching and disease. When point predictions are averaged by site, trained Qwen3.5-9B closely tracks reference cover across seven of the eight prevalent CATAMI major groups ($r = 0.83\text{--}0.99$) with mean error below 7 percentage points (Fig.~\ref{fig:monitoring}a, b). At the same time, even under conservative unquantized cloud H100 upper bounds, compact 4B--9B models cost at least 20 to 120 times less than proprietary APIs and run more than 100 times faster than manual platform annotation (Fig.~\ref{fig:monitoring}c). Because a jointly trained multi-task model performs comparably to six separate single-task models with no detectable accuracy loss (Supplementary Fig.~4a), monitoring agencies can maintain one model instead of separate pipelines. In practice, BenthicSage complements dedicated systems such as CoralNet~\cite{beijbom2015coralnet,chen2021coralnet} and bespoke fauna detectors~\cite{ditria2020fish,liu2021cots}, mirroring general-purpose Earth-observation and biomedical foundation models~\cite{rolf2021mosaiks,wu2026unibiomed}. Specialist networks remain valuable where teams can engineer task-specific workflows. By contrast, a single CATAMI-grounded model offers a low-cost, standardized workflow across diverse survey programmes.

These results also carry ecological implications beyond annotation speed. First, because BenthicSage reports cover in one CATAMI vocabulary, site-level estimates from different surveys can be compared directly, which allows spatial variation in benthic community composition to be mapped across reefs and regions (Fig.~\ref{fig:monitoring}a, d). Second, repeated surveys processed with the same model could reveal community shifts, such as declining coral cover alongside rising macroalgae, that signal ecosystem degradation. Third, the same records could track ecological recovery after disturbances such as bleaching events, cyclones and COTS outbreaks, helping managers judge whether reefs are regaining coral cover. The second and third uses require repeated multi-year surveys, which the current benchmark does not yet include.

Comparing plain prompting (Z0), taxonomy prompting (Z1 and Z2) and fine-tuning clarifies what domain training contributes. Without the CATAMI label list, untuned open-weight models fail mainly through formatting and naming errors, whereas proprietary models follow the schema but invent invalid taxonomic paths. Supplying valid CATAMI paths and text examples removes almost all formatting errors (Fig.~\ref{fig:labels-and-data}c). However, prompting alone leaves a clear split across tasks. Proprietary models approach BenthicSage on organism occurrence, fauna detection and coral genus identification, likely because general pretraining already supports recognizing broad animal taxa and common genera. By contrast, they trail all four BenthicSage models by 14 to 51 percentage points on benthic cover, habitat identification and coral health (Fig.~\ref{fig:labels-and-data}a). Inspecting predicted paths explains why this gap persists. Untuned models frequently misassign visual morphotypes to neighbouring CATAMI nodes or predict finer levels than the image supports (Fig.~\ref{fig:labels-and-data}c). This pattern mirrors biomedical language benchmarks where prompting cannot substitute for domain fine-tuning on structured extraction and classification~\cite{chen2025bionlp}. Grounding visual cues in an ecological hierarchy therefore requires paired image supervision rather than prompt engineering alone.

Beyond prompting, our scaling and architecture comparisons highlight what drives accuracy after domain training. Within the Qwen3.5 family, the 4B and 9B models achieve nearly identical scores across all six tasks. Scaling up to Qwen3.8-27B yields no classification gain and lowers fauna detection F1 relative to Qwen3.5-4B (Fig.~\ref{fig:overall-results}a, b). Similar diminishing returns from larger model size have been reported in computational pathology benchmarks~\cite{bareja2026pathbench}. Conversely, model family matters at similar parameter counts, because InternVL3.5-8B performs comparably to Qwen on whole-image classification but trails on point-level benthic cover and fauna detection. Together with our training-size curves, these results show that data coverage and spatial grounding outweigh raw parameter count. Training on just 10\% of the images already moves compact Qwen models ahead of prompted proprietary models on CATAMI-path tasks. In addition, benthic cover growth forms, coral identification and fauna detection continue to improve through 100\% of the training data (Fig.~\ref{fig:labels-and-data}b). For marine monitoring agencies, this finding has direct operational value~\cite{obura2019monitoring}. Compact 4B to 9B open-weight models can run locally on a single workstation GPU, and the 4B model fits on one consumer-grade graphics card. Such lower-cost hardware or quantized weights could further reduce inference cost below our cloud H100 estimates. Local deployment also avoids recurring API fees and supports offline shipboard or field-station workflows where data governance restricts cloud uploads.

Despite strong performance at coarse taxonomic levels, our error breakdowns identify four bottlenecks with direct ecological consequences. On benthic cover growth forms, accuracy drops sharply on rare taxa, and trained Qwen3.5-9B scores zero F1 on nine rare classes with fewer than 85 test points (Fig.~\ref{fig:hard-cases}a and Supplementary Fig.~2). On fauna detection, localization degrades on small or crowded individuals, limiting automated counts of cryptic invertebrates or dense fish schools (Fig.~\ref{fig:hard-cases}b, c). On coral health, models frequently misclassify pale or partly bleached corals as healthy, which would understate early thermal stress during bleaching events (Fig.~\ref{fig:hard-cases}d). Across ocean regions, growth-form accuracy mirrors training representation, falling from 0.80 in Temperate Australia to 0.18 in the Atlantic and Central America (Fig.~\ref{fig:monitoring}d). However, the operational impact of these errors depends on the management level, as observed in agricultural weed monitoring~\cite{shen2026weednet}. Routine reef-health reporting often relies on category cover, where BenthicSage already exceeds 0.72 accuracy across all six regions and site-level cover tracks reference cover for seven of eight prevalent CATAMI major groups. By contrast, monitoring at the growth-form level remains unresolved. On the routine expert point annotations in ReefVitals, category cover accuracy remains moderate (0.67 mean), whereas growth-form accuracy falls to 0.19--0.35 across both BenthicSage and prompted proprietary models (Fig.~\ref{fig:hard-cases}e and Supplementary Fig.~3e). Human observers themselves show the greatest disagreement at fine coral life-form levels in underwater imagery~\cite{ninio2003observers}. Benthic-VLBench therefore leaves clear room for improvement at fine taxonomic depth and provides a realistic target for future methods.

Several limitations bound how these results should be interpreted. First, harmonizing five public datasets into CATAMI v1.4 cannot recover taxonomic detail that the source annotations omitted. Mapped labels are therefore capped by source granularity and are not equivalent to expert re-annotation from scratch. Similarly, absence labels derived from random point surveys are incomplete, because an unmarked rare taxon may appear elsewhere in the frame. Second, coral health states are attributes outside the CATAMI v1.4 hierarchy. In our benchmark, predation scars appear only in training, and ReefVitals coral disease photographs are close-up frames that differ visually from wider survey transects. Third, the current data are uneven across regions and habitats. Most BenthicNet imagery comes from Australian surveys, mainly on temperate reefs, whereas the remaining sources focus on tropical coral reefs and their fish, including sites in Australia, Thailand, Hawaii and the Red Sea~\cite{saleh2020deepfish,noaa2022bleaching,sauder2025coralscapes}. This composition reflects the CATAMI-compatible annotations currently available, whereas the approach can extend to other regions as additional datasets are added. Cross-source generalization also depends strongly on the source and task. Holding out Coralscapes or NOAA from training reduces accuracy on the omitted source, whereas holding out DeepFish has minimal effect on fauna detection (Supplementary Fig.~5). Likewise, our primary test split measures generalization to unseen sites within surveyed regions rather than unsampled ocean basins. Fourth, overlap between public marine datasets and general VLM pretraining corpora cannot be excluded, as noted in computational pathology benchmarks~\cite{bareja2026pathbench}. Our scene-isolated splits nonetheless prevent data leakage during BenthicSage training. Finally, multi-seed stability was verified only on Qwen3.5-4B (Supplementary Fig.~4b), and the ReefVitals expert point test set spans 18 images across five scene units with wide confidence intervals.

Three priorities follow for automated benthic monitoring. First, benchmark coverage should expand across under-represented regions, rare morphotypes and repeated multi-year transects, so that models can track temporal ecosystem change. Aligning new survey collections with findable, accessible, interoperable and reusable (FAIR) marine metadata standards~\cite{schoening2022fair} and open repositories such as FathomNet~\cite{katija2022fathomnet} will simplify mapping them and further ReefVitals annotations to CATAMI. To this end, we treat Benthic-VLBench and BenthicSage as an ongoing effort, with future releases adding datasets, tasks and regions contributed by monitoring programmes. Scaling this effort depends on coordination and communication as much as on modelling, because label mappings, data-sharing agreements and annotation protocols must be agreed across institutions. Global seagrass mapping faces the same need, where further gains depend on internationally coordinated field data for training and validation~\cite{peng2026seagrass}. Second, embedding compact BenthicSage models into human-in-the-loop annotation platforms can extend earlier machine-assisted marine workflows~\cite{zurowietz2018maia}. In such a workflow, models pre-label common categories so marine scientists can focus expert review on rare taxa, early bleaching and growth-form verification. Third, pairing CATAMI-grounded vision-language models with stronger spatial localization heads or high-resolution tiling may overcome current limits on small and crowded fauna. Together, Benthic-VLBench and BenthicSage provide an open, standardized starting point that monitoring programmes in other regions can extend with their own imagery, turning growing underwater image archives into comparable benthic monitoring records.

\section{Methods}\label{sec:methods}

\begin{figure}[!tbp]
\centering
\includegraphics[width=\textwidth]{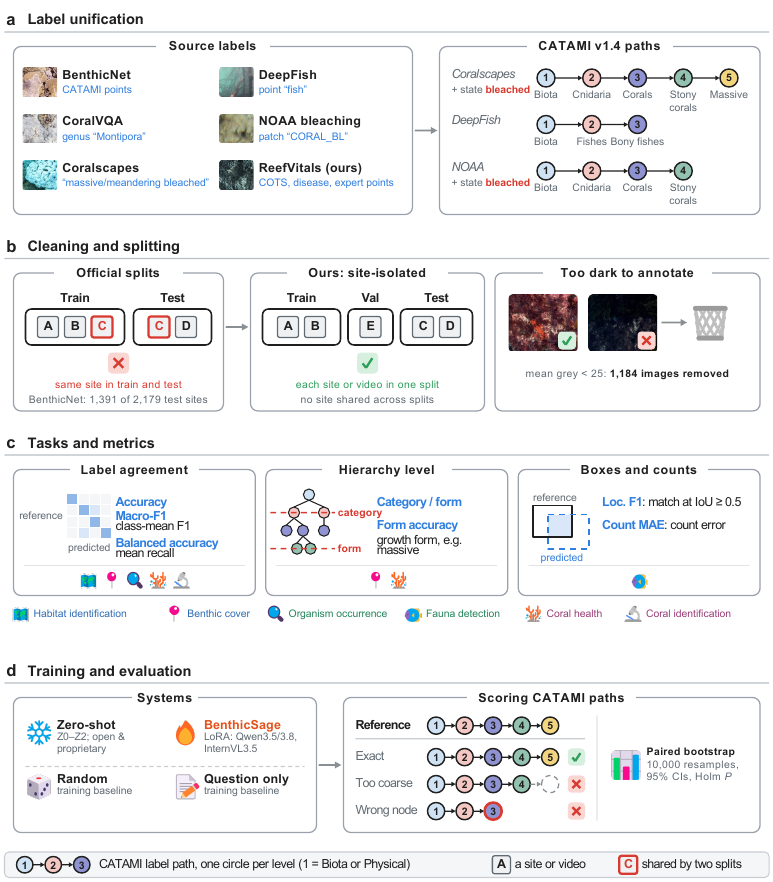}
\caption{Construction and evaluation pipeline of Benthic-VLBench. \textbf{a}, Source labels are mapped to the deepest supported CATAMI v1.4 label paths, with coral condition retained as a separate attribute. \textbf{b}, Every survey site or video is assigned to a single split, and images too dark to annotate are excluded. \textbf{c}, The six tasks follow three monitoring themes (as in Fig.~\ref{fig:dataset-overview}a) and are scored with three metric families defined in equations~(\ref{eq:acc-f1})--(\ref{eq:loc-count}), with icons marking the tasks per family. \textbf{d}, All systems in Fig.~\ref{fig:settings} are evaluated by exact CATAMI path matching with 95\% intervals and Holm-adjusted two-sided $P$ values from 10,000 paired bootstrap resamples. Circles denote CATAMI levels, and lettered squares denote survey sites or videos (outlined in red when shared across splits). Crown-of-thorns starfish (COTS) videos supply starfish detection imagery.}
\label{fig:method-overview}
\end{figure}

Benthic-VLBench evaluates whether vision-language models (VLMs) can analyse benthic imagery within the CATAMI taxonomic hierarchy. Meeting this objective sets three requirements. The benchmark needs CATAMI-aligned reference answers and scene-isolated splits that prevent site memorization. It also needs tasks aligned with marine monitoring goals, paired with metrics that penalize invalid paths. Finally, it requires a uniform evaluation protocol and paired statistical inference across open-weight models, proprietary models and baselines. Figure~\ref{fig:method-overview} summarizes this construction and evaluation pipeline.

\subsection{Benchmark construction}\label{sec:m-data}

CATAMI v1.4 is a hierarchical classification scheme of 289 nodes used across Australian benthic surveys~\cite{althaus2015catami}. Its classes follow visually observable traits, such as coral growth form or sediment grain size, allowing institutions to combine records across surveys and years. We therefore adopted CATAMI v1.4 as the sole taxonomic label space. Every taxonomic reference answer is a full root-to-taxon path separated by greater-than signs, such as Biota $>$ Cnidaria $>$ Corals $>$ Stony corals.

No single public dataset covers all tasks required in routine benthic monitoring. To span these tasks, we combined five public collections with our ReefVitals collection (Supplementary Table~1). BenthicNet~\cite{lowe2025benthicnet} supplies CATAMI random point annotations, CoralVQA~\cite{han2025coralvqa} supplies regional coral genus questions, and Coralscapes~\cite{sauder2025coralscapes} supplies dense reef segmentation masks. DeepFish~\cite{saleh2020deepfish} contributes fish counts and segmentation masks, and NOAA~\cite{noaa2022bleaching} contributes close-up patches of healthy and bleached corals.

To cover monitoring targets absent from public datasets, our team collected and annotated ReefVitals across three components. First, footage of crown-of-thorns starfish (COTS) and coral feeding scars contributes 1,960 sampled frames from 76 survey videos (up to 40 annotated and 4 empty frames per video, resized to 1,920 pixels on the long edge), carrying 2,150 starfish boxes and 1,193 feeding-scar boxes. Second, 247 underwater close-up photographs of coral disease (163 skeletal eroding band and 84 brown band disease across 21 sampling dates) were annotated by our marine scientists with disease state and CATAMI growth form, supplying the sole coral disease cases in the benchmark. Because these close-ups are visually distinct from other sources, test performance on disease states primarily evaluates separation between the two diseases. Third, our marine scientists annotated 56 full-resolution survey images (47 COTS video frames and 9 BenthicNet images) on the web annotation platform, yielding 6,636 scoreable CATAMI v1.4 and coral-condition point labels (capped at 200 points per image). Rather than labelling random grids, annotators actively placed 32 to 286 points per image across diverse benthic taxa, capturing routine expert annotation practice alongside platform timing logs.

To place all six collections into one label space, each source label was mapped to the deepest CATAMI v1.4 node that its definition supports (Fig.~\ref{fig:method-overview}a). Coarser source tags were mapped to coarser CATAMI nodes, and non-seafloor tags such as transect tools or debris were discarded. Ambiguous labels were never treated as evidence of class presence and were used to block potentially masked absence questions. Because CATAMI does not encode coral health, we retained condition as a separate attribute with six values: healthy, bleached, dead, skeletal eroding band, brown band disease and predation. Predation occurs only in training, whereas the remaining five states are evaluated at test time. For CoralVQA, every question was verified against underlying Seaview point annotations in the queried image region, and questions mentioning the target genus in the prompt were removed. Our marine scientists reviewed all source-to-CATAMI mappings and confirmed consistency with CATAMI v1.4 definitions.

Before question generation, images too dark to reveal seafloor structure (mean greyscale luminance below 25 on a 0--255 scale) were excluded. To ensure identical visual input across open-weight and proprietary systems, images exceeding 524,288 pixels were downscaled proportionally. Point and bounding-box coordinates were stored on a normalized 0--1,000 scale and therefore remain invariant to resizing.

Reliable evaluation requires test sites unseen during training. Images from the same site, video or sampling date share lighting, background and often identical organisms, allowing models to recognize locations rather than taxa. However, official splits in several source datasets allow such overlap. In BenthicNet, 1,391 of 2,179 official test sites also appear in its training or validation splits. In NOAA, 158 of 240 sites span multiple splits, and in the COTS videos, 206 sequences overlap across the raw splits. We therefore enforced strict scene-level isolation so every survey site, video, habitat or sampling date appears in only one split (Fig.~\ref{fig:method-overview}b). Shared-site BenthicNet test images were discarded, leaving 364 isolated test sites (8,240 images after luminance filtering). NOAA sites, ReefVitals videos and ReefVitals disease sampling dates were reassigned at the scene level. CoralVQA images were aligned to BenthicNet splits by shared Seaview survey sites, and Coralscapes and DeepFish retained their scene-level official splits. ReefVitals point-annotation images inherited the splits of their source surveys. Exact SHA-256 and 64-bit perceptual hash audits verified zero exact or near-duplicate images across splits (Supplementary Table~2). The resulting benchmark contains 38,146 unique images and 53,875 questions across training, validation and test splits, measuring generalization to unseen sites within surveyed regions.

\subsection{Tasks and evaluation metrics}\label{sec:m-tasks}

The six tasks follow three monitoring themes aligned with Essential Ocean Variables~\cite{miloslavich2018eov}, with two tasks per theme (Figs.~\ref{fig:dataset-overview}a and \ref{fig:method-overview}c). Under seabed cover, habitat identification asks for the dominant CATAMI major group covering the image, and benthic cover asks for the CATAMI label at each numbered point. Under occurrence and abundance, organism occurrence asks whether a named CATAMI taxon (including all descendant nodes) is visible, and fauna detection asks for bounding boxes and counts of a named animal class (or counts alone on count-only DeepFish frames). Under coral status, coral health asks for both the CATAMI label and health condition of a marked or close-up coral, and coral identification asks for the coral genus in a specified region.

We capped question counts per class so majority-class guessing cannot solve any task. For benthic cover, each image forms one request listing all scoreable points (up to 200 points per image). The test split contains 746 benthic cover images carrying 10,382 points across BenthicNet and ReefVitals. For the other five tasks, up to four questions on the same image were grouped into one multi-question request (1,420 test requests carrying 1,973 questions), using the same grouped format in training and testing. Full prompt templates, balancing caps and answer schemas are documented in Supplementary Table~3 and Supplementary Methods.

Each task is scored with two metrics from three metric families (Fig.~\ref{fig:method-overview}c). Higher values are better for every metric except count mean absolute error (MAE), where smaller values are better. Let $Q$ denote the test questions of a task, and let $y_q$ and $\hat{y}_q$ denote the reference answer and parsed prediction for question $q$. CATAMI paths must match exactly after normalizing letter case and whitespace. Any missing, truncated, unparseable or non-CATAMI answer counts as wrong and remains in the denominator.

Habitat identification, coral identification and coral health assign one reference label per question and are scored by label agreement using accuracy ($\mathrm{Acc}$) and macro-averaged F1 ($\mathrm{F1}_{\mathrm{macro}}$). For reference class set $C$,
\begin{equation}\label{eq:acc-f1}
\begin{gathered}
\mathrm{Acc}=\frac{1}{|Q|}\sum_{q\in Q}\mathbf{1}\left[\hat{y}_q=y_q\right],\\
\mathrm{F1}_c=\frac{2\,\mathrm{TP}_c}{2\,\mathrm{TP}_c+\mathrm{FP}_c+\mathrm{FN}_c},\qquad
\mathrm{F1}_{\mathrm{macro}}=\frac{1}{|C|}\sum_{c\in C}\mathrm{F1}_c,
\end{gathered}
\end{equation}
where $\mathbf{1}[\cdot]$ equals 1 when its argument holds and 0 otherwise, and $\mathrm{TP}_c$, $\mathrm{FP}_c$ and $\mathrm{FN}_c$ are true positives, false positives and false negatives for class $c$. Macro-averaged F1 weights all classes equally, preventing frequent classes from dominating the score. Habitat identification and coral identification use $\mathrm{Acc}$ and $\mathrm{F1}_{\mathrm{macro}}$, whereas coral health scores condition using $\mathrm{F1}_{\mathrm{macro}}$ over the five evaluated states (healthy, bleached, dead, skeletal eroding band and brown band disease).

Organism occurrence uses binary yes-or-no answers across $|K|=30$ queried CATAMI classes in the test split, with $Q_k$ denoting questions that query class $k$. To weight present and absent queries equally, we compute balanced accuracy ($\mathrm{BAcc}$) and per-class macro-averaged F1 ($\mathrm{F1}_{\mathrm{macro}}^{\mathrm{pres}}$):
\begin{equation}\label{eq:presence}
\mathrm{BAcc}=\tfrac{1}{2}\left(\mathrm{TPR}+\mathrm{TNR}\right),\qquad
\mathrm{F1}_{\mathrm{macro}}^{\mathrm{pres}}=\frac{1}{|K|}\sum_{k\in K}\tfrac{1}{2}\left(\mathrm{F1}_{k,\mathrm{yes}}+\mathrm{F1}_{k,\mathrm{no}}\right),
\end{equation}
where $\mathrm{TPR}$ and $\mathrm{TNR}$ are true positive and true negative rates, and $\mathrm{F1}_{k,\mathrm{yes}}$ and $\mathrm{F1}_{k,\mathrm{no}}$ are F1 scores over $Q_k$ treating yes and no as the positive class, respectively.

Benthic cover references stop at varying depths of the CATAMI hierarchy and are therefore projected to a fixed evaluation level $\ell$. The category cover level comprises the CATAMI major groups, namely the 16 first-level Biota classes plus consolidated (hard) and unconsolidated (soft) substrate (18 classes in total). The growth-form level comprises 30 finer Biota classes, mostly growth forms such as massive stony corals, that meet minimum point and dataset thresholds in the full site-disjoint test pool, fixed before any model was evaluated. Let $L_\ell$ denote the classes at level $\ell$, and let $a\preceq b$ denote that $a$ equals $b$ or is an ancestor of $b$. A path $p$ projects to level $\ell$ by
\begin{equation}\label{eq:project}
\pi_\ell(p)=
\begin{cases}
c, & \text{if } c\in L_\ell \text{ and } c\preceq p,\\
\varnothing, & \text{otherwise}.
\end{cases}
\end{equation}
Predictions deeper than $\ell$ are truncated upward to $\ell$, whereas coarser or invalid predictions map to $\varnothing$ and count as wrong. Level-specific accuracy ($\mathrm{Acc}_\ell$) and macro-averaged F1 ($\mathrm{F1}_{\mathrm{macro},\ell}$) apply equation~(\ref{eq:acc-f1}) to $\pi_\ell(\hat{y}_q)$ and $\pi_\ell(y_q)$ over points whose reference reaches level $\ell$, averaging $\mathrm{F1}_{\mathrm{macro},\ell}$ over frozen class sets (9 category and 30 growth-form classes). In coral health, taxonomic depth is evaluated via growth-form accuracy ($\mathrm{Acc}_{\mathrm{form}}$), defined as exact-path accuracy over the subset $Q_{\mathrm{form}}$ of test questions whose reference specifies a growth form deeper than Stony corals ($|Q_{\mathrm{form}}|=220$).

Fauna detection is scored jointly on localization and counting. Predicted and reference boxes are matched greedily one to one in descending order of intersection over union,
\begin{equation}\label{eq:iou}
\mathrm{IoU}(b,b')=\frac{|b\cap b'|}{|b\cup b'|},
\end{equation}
accepting pairs with $\mathrm{IoU}\geq 0.5$. Pooling matched pairs ($\mathrm{TP}$), unmatched predicted boxes ($\mathrm{FP}$) and unmatched reference boxes ($\mathrm{FN}$) across all box-localization test questions yields micro-averaged localization F1 ($\mathrm{F1}_{\mathrm{loc}}$), and counting across all fauna detection questions (including zero-count and count-only frames) is scored by MAE:
\begin{equation}\label{eq:loc-count}
\mathrm{F1}_{\mathrm{loc}}=\frac{2\,\mathrm{TP}}{2\,\mathrm{TP}+\mathrm{FP}+\mathrm{FN}},\qquad
\mathrm{MAE}=\frac{1}{|Q|}\sum_{q\in Q}\left|\hat{n}_q-n_q\right|,
\end{equation}
where $n_q$ and $\hat{n}_q$ denote the reference and predicted counts.

\subsection{Models, training and evaluation protocol}\label{sec:m-eval}

We selected four open-weight VLM backbones to separate parameter scale from model family. Qwen3.5-4B and Qwen3.5-9B~\cite{qwen2026qwen35} vary scale within one architecture family, whereas InternVL3.5-8B~\cite{wang2025internvl35} matches the 9B size class from a distinct family. Qwen3.8-27B~\cite{qwen2026qwen38} is both larger and newer than Qwen3.5, so scale effects are interpreted conservatively between Qwen3.5-4B and Qwen3.5-9B. We also evaluated three proprietary frontier models zero-shot: Gemini 4 Hydrogen, GPT-6.2 Sol and Claude Sonnet 5.5.

All four open-weight models were fine-tuned on the 42,526 training requests with one shared low-rank adaptation (LoRA) configuration~\cite{hu2022lora} in LLaMA-Factory~\cite{zheng2024llamafactory}, with no per-model hyperparameter tuning. LoRA adapters (rank $r=16$, $\alpha=32$, dropout $0.05$) were applied to all linear layers, including the vision encoder, with the multimodal projector kept frozen. Models were trained for 3 epochs (3,987 steps) in bf16 precision using AdamW (peak learning rate $10^{-4}$, cosine decay, 3\% warmup, global batch size 32, seed 42, reasoning mode disabled). The three smaller models were trained on two H100 GPUs using data parallelism, whereas Qwen3.8-27B was trained on four H100 GPUs using DeepSpeed ZeRO-3~\cite{rajbhandari2020zero} (resumed once from checkpoint due to job wall-time limits). We evaluated the final checkpoint of every run without validation-based checkpoint selection.

For open-weight inference, merged LoRA weights (and untuned base weights for zero-shot runs) were served with vLLM~\cite{kwon2023vllm} using greedy decoding ($\mathrm{temperature}=0$, $\mathrm{seed}=42$), a 20,480-token context window, no system prompt and no constrained decoding. Automated template verification confirmed token-for-token identity between LLaMA-Factory training prompts and vLLM inference prompts for every trained model.

For closed-weight comparison, proprietary models were queried via OpenRouter with pinned upstream providers (Google AI Studio, OpenAI and Anthropic) and fallbacks disabled, using versioned endpoints (\texttt{google/gemini-4-hydrogen-20261112}, \texttt{openai/gpt-6.2-sol-20261117} and \texttt{anthropic/claude-sonnet-5.5-20260928}). Requests used the same resized images and verbatim prompts as open-weight zero-shot evaluation. All three endpoints used medium reasoning effort with an 8,192-token reasoning budget on top of the open-weight answer budget. Endpoint-supported sampling controls were applied where accepted. Gemini 4 Hydrogen used $\mathrm{temperature}=0$ and $\mathrm{seed}=42$, and GPT-6.2 Sol used $\mathrm{seed}=42$. Claude Sonnet 5.5 accepts neither parameter in reasoning mode. Realized reasoning token consumption differed across providers under the shared medium setting and is documented in Supplementary Table~6 and Supplementary Methods.

To disentangle CATAMI taxonomy knowledge from visual recognition, zero-shot models were evaluated under three prompt variants (Fig.~\ref{fig:settings}). Plain prompting (Z0) supplies only the task request without CATAMI definitions or label lists. Label-list prompting (Z1) prepends the valid CATAMI paths for the queried tasks, derived strictly from task definitions rather than test answers. One-shot text prompting (Z2) appends one text-only training example per task to Z1 without images. By contrast, trained BenthicSage models always received only the plain Z0 prompt at inference time. Finally, to quantify non-visual shortcuts, two image-free baselines were built solely from the training split and predict no boxes. The Random baseline draws answers uniformly from distinct training labels per task, and Question only returns the most frequent training answer given cues present in the question text.

\subsection{Monitoring, efficiency and ablation analyses}\label{sec:m-analyses}

To assess training data requirements (Fig.~\ref{fig:labels-and-data}b), we trained InternVL3.5-8B, Qwen3.5-4B and Qwen3.5-9B on nested image-level subsets containing 10\%, 25\%, 50\% and 100\% of the training split under the same shared LoRA setup. For error diagnosis (Fig.~\ref{fig:hard-cases}), the 30 growth-form classes were partitioned into three equal tiers of ten by training point frequency. Fauna detection was stratified by reference animal count and test box-area tertiles. Benthic cover accuracy was also evaluated separately on BenthicNet (728 images, 8,054 points) and ReefVitals expert point annotations (18 images, 2,328 points).

To evaluate site-level benthic cover estimation (Fig.~\ref{fig:monitoring}a, b), trained Qwen3.5-9B and Qwen3.5-4B were run on the full site-disjoint test pool (8,240 images, 364 sites). Point predictions were averaged within each site to obtain predicted percentage cover per category and compared against reference site cover using Pearson $r$ and percentage-point MAE, benchmarked against a constant dataset-mean baseline. For regional analysis (Fig.~\ref{fig:monitoring}d), all BenthicNet test surveys were assigned to six ocean regions solely by geographic coordinates before inspecting scores. Unseen sites from surveys present in training were also compared against sites from surveys absent from training.

Inference cost and annotation speed (Fig.~\ref{fig:monitoring}c) were compared on the full test suite. Open-weight costs were computed on unquantized bf16 weights at US\$4.40 per H100 GPU hour, the median US on-demand cloud list price across 16 providers (range US\$2.99--12.29) as of November 2026. Because Slurm job wall-clock time includes single-batch server startup and model loading on cloud H100 pricing, job-level costs (US\$0.17--0.19 per 1,000 images for 4B--9B models; US\$0.71 for 27B) act as conservative upper bounds relative to pure generation (US\$0.08--0.11 for 4B--9B; US\$0.37 for 27B; Supplementary Table~5). Quantized weights, persistent serving or lower-cost local hardware could further reduce routine deployment costs. Proprietary costs used actual API billing logs. Manual annotation speed was derived from platform event logs of our marine scientists annotating 117 images (15,078 points, capping inter-action gaps at 5~min). Because expert timing includes image review and point placement whereas model timing covers label inference on given points, speed ratios represent order-of-magnitude comparisons.

Four stability and transfer experiments are reported in Supplementary Figs.~4 and 5. To test unified multi-task learning, six single-task Qwen3.5-4B models were trained on individual tasks and compared with the unified model (five tasks under single-question requests and benthic cover on the main test set). To measure training stochasticity, Qwen3.5-4B was retrained across three random seeds (42, 43 and 44). To check prompt sensitivity, grouped multi-question requests were compared against single-question inference on the same test items, and reverting CATAMI label path to the training phrase label path was evaluated on the validation split. To quantify cross-source transfer, leave-one-source-out training excluded Coralscapes, DeepFish or NOAA for Qwen3.5-4B, Qwen3.5-9B and Qwen3.8-27B.

\subsection{Statistics and reproducibility}\label{sec:m-stats}

Uncertainty and pairwise system comparisons were quantified using a paired percentile bootstrap~\cite{efron1993bootstrap} with $B=10{,}000$ resamples and a fixed random seed (Fig.~\ref{fig:method-overview}d). Because questions from the same survey site or image are correlated, whole independent units were resampled with replacement. For benthic cover, we resampled survey sites and scene units ($n=309$ test units: 304 BenthicNet sites and 5 ReefVitals scene units), whereas for the remaining five tasks, we resampled images ($n=1{,}379$ test images). In each resample $b$, every metric $M$ was recomputed for all systems on identical resampled units, giving the paired difference
\begin{equation}\label{eq:bootstrap}
\Delta^{(b)}=M_A^{(b)}-M_B^{(b)},\qquad b=1,\dots,B,
\end{equation}
between systems $A$ and $B$. The 2.5th and 97.5th percentiles of $\Delta^{(b)}$ define the 95\% confidence interval.

Two-sided empirical paired bootstrap $P$ values were computed as
\begin{equation}\label{eq:pvalue}
P=\min\!\left(1,\;\frac{2\min\left(\#\{\Delta^{(b)}\le 0\}+1,\;\#\{\Delta^{(b)}\ge 0\}+1\right)}{B+1}\right),
\end{equation}
yielding a minimum resolution of $P\approx 0.0002$ at $B=10{,}000$. To control family-wise error across multiple comparisons, $P$ values were adjusted using the Holm step-down procedure~\cite{holm1979} within each of seven comparison families: trained versus Z0, trained versus Question only, Z2 versus Z0 together with open-weight Z2 versus trained, pairwise trained models, unified versus single-task models, leave-one-source-out versus full training and proprietary Z2 versus trained models. One system is reported as significantly ahead of or behind another only when Holm-adjusted $P<0.05$, with smaller count MAE denoting better performance. Otherwise, systems are reported as similar. Test-set bootstrap intervals capture sampling variability of the test units, whereas training stochasticity is assessed separately through the three-seed runs. Site-level cover correlation and regional accuracy intervals (Fig.~\ref{fig:monitoring}b, d) used 10,000 site-bootstrap resamples across all 364 test sites, and BenthicNet versus ReefVitals comparisons (Fig.~\ref{fig:hard-cases}e) used 10,000 image-bootstrap resamples.

Large language models (LLMs) were used as assistive tools for language polishing, code refactoring and formatting verification during manuscript preparation. All experimental designs, data analyses, reported numbers, statistical tests and scientific conclusions were independently executed and verified by the authors against primary code outputs and frozen data records.

\backmatter

\bmhead{Data availability}
Benthic-VLBench is publicly available on Hugging Face at \url{https://huggingface.co/datasets/CSIRO-PhysicalAI/Benthic-VLBench}. The release contains the annotations, frozen split manifests, task files, evaluation outputs and raw model predictions under a CC BY 4.0 licence. Questions and answers derived from CoralVQA follow the CC BY-NC 4.0 licence of that source. Public underwater images keep their original licences: BenthicNet (CC BY 4.0, CC BY 3.0 and US Public Domain), CoralVQA (CC BY-NC 4.0), Coralscapes (Apache-2.0) and DeepFish (CC BY 4.0, DOI 10.25903/5f617fb6d6e0e). Per-image licences and source citations are listed in the release. NOAA coral bleaching patches are not redistributed and are retrieved from NOAA InPort record 67962 with a download script in the code repository. ReefVitals images used in the benchmark tasks are included in the same release under a CC BY 4.0 licence, except five expert-point images from the XL Catlin Seaview Survey, which keep their CC BY 3.0 licence. Source data are provided with this paper.

\bmhead{Code availability}
Code for dataset construction, scoring, paired bootstrap analysis, training and inference, together with configuration files and the CATAMI v1.4 label-mapping tables, is available at \url{https://github.com/bingqingzhang/BenthicSage} under the Apache-2.0 licence. BenthicSage model weights are available on Hugging Face under the Apache-2.0 licence at \url{https://huggingface.co/collections/CSIRO-PhysicalAI/benthicsage}. The collection provides LoRA adapters for all four open-weight models and merged weights for Qwen3.5-9B. Use of the weights is also subject to the licence of each base model.

\bmhead{Acknowledgements}
We thank CSIRO and the Australian Institute of Marine Science for providing the crown-of-thorns starfish survey videos, and CSIRO for computing resources on the Virga high-performance computing cluster.

\bmhead{Funding}
This work was supported by the Great Barrier Reef Foundation under project 2026 CCIP-BR-03 (Machine Learning-based Interactive Validation and Analytics for COTS Surveys), CSIRO's Science Leader Project R-91559, the Office of the Ministry of Higher Education, Science, Research and Innovation, Thailand, under the Reinventing University System/Visiting Professor Program for the year 2026, and the Australian Research Council Discovery Project DP230101753.

\bmhead{Author contributions}
B.Z., J.L., Y.L., B.K., A.S., J.C., S.S. and X.L. conceived and designed the study. Y.L., R.B., S.S., P.C. and M.Y. collected and annotated the data, and B.Z. constructed the benchmark. B.Z., J.L. and Y.L. developed the code and performed the experiments. B.Z., J.L., B.K., R.B., A.S. and X.L. analysed and interpreted the results. B.Z. wrote the manuscript, and J.L., Y.L., B.K., R.B., A.S., J.C., S.S., X.L. and S.W. revised it. All authors approved the final manuscript.

\bmhead{Competing interests}
The authors declare no competing interests.

\bibliography{references}

\end{document}


\maketitle

\section{Data sources, mapping and splits}\label{supp:data}

Benthic-VLBench combines five public underwater image collections with our ReefVitals collection under the CATAMI v1.4 taxonomic hierarchy. Supplementary Table~1 summarizes the original annotations, CATAMI mapping rules, licences, split units, cleaned image records and images used in tasks for each source.

\begin{table}[ht]
\centering
\scriptsize
\setlength{\tabcolsep}{2.5pt}
\caption{Data sources, CATAMI v1.4 mapping, licences, split units and image counts in Benthic-VLBench. Records report cleaned images after mapping and split isolation; task images report unique source images appearing in the six tasks after luminance filtering ($< 25$ mean greyscale excluded). ReefVitals is listed by its three field-collected components; seven of the 56 ReefVitals expert-point images reuse underlying benchmark frames and inherit their original splits. Licensing for public sources follows their upstream releases; ReefVitals release terms are noted in Data availability.}\label{supp-tab:sources}
\begin{tabularx}{\textwidth}{>{\raggedright\arraybackslash}p{1.9cm} >{\raggedright\arraybackslash}p{1.9cm} >{\raggedright\arraybackslash}X >{\raggedright\arraybackslash}p{1.45cm} >{\raggedright\arraybackslash}p{1.85cm} r r}
\toprule
Source & Original annotation & CATAMI v1.4 mapping & Licence & Split unit (tr/va/te) & Records (tr/va/te) & Task img. (tr/va/te) \\
\midrule
BenthicNet & Random CATAMI points & Native CATAMI; merged to v1.4; EAM / Anthropogenic excluded & CC BY 4.0 / 3.0 / PD & Site (2,275/\allowbreak 231/\allowbreak 364) & 64,933/1,000/8,312 & 29,428/995/1,209 \\
CoralVQA & Regional coral genus VQA & 34 genera + 2 aliases $\to$ Stony corals; point-verified & CC BY-NC 4.0 & Seaview site (231/18/31) & 2,000/140/347 & 907/34/133 \\
Coralscapes & 39-class dense masks & 39-entry map to deepest certain node; connected boxes & Apache-2.0 & Official dive-site split & 1,517/166/392 & 1,352/61/242 \\
DeepFish & Fish counts and masks & Fish $\to$ Biota $>$ Fishes; seg masks $\to$ boxes & CC BY 4.0 & Habitat (12/3/4) & 541/133/158 & 503/24/92 \\
NOAA bleaching & 224$\times$224 healthy / bleached patches & Stony corals + healthy or bleached state & Citation req. (script only) & Site (188/22/30) & 8,183/1,503/733 & 2,000/80/300 \\
ReefVitals (COTS video) & COTS and scar boxes & COTS $\to$ Sea stars; scars $\to$ Stony corals + predation (train only) & CC BY 4.0 & Video (60/5/11) & 1,455/115/390 & 456/7/36 \\
ReefVitals (coral disease) & Disease state (SEB/BrB) + form & Stony corals morphotype + SEB or BrB state & CC BY 4.0 & Sampling date (12/5/4) & 170/26/51 & 170/18/46 \\
ReefVitals (expert points) & Routine expert CATAMI points & Direct CATAMI v1.4 paths + healthy/\allowbreak dead/\allowbreak predation & CC BY 4.0 & Parent video/site (6/2/5) & 35/3/18 & 35/3/18 \\
\midrule
Total & Six monitoring tasks & 289 CATAMI v1.4 nodes + 6 health states & CC BY 4.0 (annot.) & Scene-isolated & 78,834/3,086/10,401 & 34,848/1,222/2,076 \\
\bottomrule
\end{tabularx}
\end{table}

\subsection{CATAMI v1.4 mapping rules and exclusions}\label{supp:mapping}

The shared taxonomy is CATAMI v1.4 (289 nodes), of which 272 nodes are valid for point labelling after excluding the 17 whole-image \texttt{Physical > Bedforms} and \texttt{Physical > Relief} nodes (200 leaf nodes). Every answer path omits the root \texttt{CATAMI} prefix and joins hierarchy levels with \texttt{ > }. Each non-native source uses an explicit mapping table recording the source label, target CATAMI path, optional coral health state, label role, countability flag and rationale (39 entries for Coralscapes, 62 for CoralVQA, 2 for ReefVitals COTS video, 2 for ReefVitals coral disease, 1 for DeepFish and 2 for NOAA). Source labels are mapped to the deepest certain CATAMI node; ambiguous composites stop at the nearest valid ancestor (for example, Coralscapes \texttt{other coral bleached} maps to \texttt{Biota > Cnidaria > Corals}). Labels assigned the \texttt{ignore} role (divers, transects, debris, background or dark regions) are excluded from all tasks. Labels assigned the \texttt{ambiguous} role (such as \texttt{other animal}, \texttt{turbinaria} or \texttt{dead clam}) are never used as positive evidence and block negative organism-occurrence queries for any descendant taxon they could conceal.

In BenthicNet, project-specific sub-labels are collapsed upward to their longest valid CATAMI v1.4 ancestor. We exclude \texttt{Biota > Microalgae} (epilithic algal matrix entries absent from CATAMI v1.4), \texttt{Anthropogenic} labels, missing or unresolvable tags, contradictory labels at identical coordinates, and points whose normalized coordinates collide after integer rounding to 0--1,000 (two points each in validation and test). The six coral health states (\texttt{alive}, \texttt{bleached}, \texttt{dead}, \texttt{skeletal eroding band}, \texttt{brown band disease} and \texttt{predation}) are recorded as attributes attached to CATAMI coral objects rather than CATAMI nodes. The state called healthy in the paper is labelled \texttt{alive} in prompts and reference answers.

\subsection{Source filtering, luminance screening and image resizing}\label{supp:filtering}

BenthicNet records are filtered to redistributable licences (CC BY 4.0, CC BY 3.0 and U.S. Public Domain), and training images south of 55$^\circ$S are excluded. CoralVQA retains only regional genus questions whose reference genus is supported by a Catlin Seaview point inside the named image region, discarding 2,065 non-genus questions, 3,099 questions without matching points, 830 unsupported answers and 7 questions containing the genus name in the prompt. In Coralscapes, 8-connected components define countable animal boxes at $\ge 500$ pixels and coral health boxes at $\ge 5{,}000$ pixels; a taxon counts as present when covering $\ge 0.2\%$ of pixels, and absence questions require $\le 25\%$ unlabelled pixels.

In ReefVitals, COTS survey videos are uniformly subsampled to at most 40 annotated frames and 4 empty frames per video (1,960 frames total) and resized to a maximum side of 1,920 pixels (LANCZOS, JPEG quality 92); feeding-scar boxes map to \texttt{Stony corals} with \texttt{predation} and enter training only. ReefVitals coral disease close-ups (247 photographs: 163 skeletal eroding band, 84 brown band disease) are EXIF-orientated and resized to a 1,920-pixel maximum side. ReefVitals expert point annotations span 56 images labelled by our marine scientists (6,636 scoreable points; six dense images subsampled to 200 points per request); stone-coral state questions from these points enter training only. DeepFish frames are subsampled with a minimum gap of 10 frames and at most 6 frames per clip, with fish boxes extracted from segmentation components $\ge 200$ pixels.

Before task construction, every image is converted to greyscale at 256-pixel maximum side, and images with mean luminance $< 25$ (on a 0--255 scale) are excluded from all tasks. This filter removes 1,184 dark records (1,166 BenthicNet, 17 NOAA and 1 ReefVitals COTS frame). During both training and inference (including proprietary API calls), images exceeding 524,288 pixels are downscaled proportionally to $\le 524{,}288$ pixels and sent as RGB PNGs so all systems see identical pixels. All point and box coordinates are normalized to integer values in $[0, 1000]$ and are invariant to image scaling.

\subsection{Scene-isolated splits and leakage audit}\label{supp:splits}

Every image and scene unit belongs to exactly one split. In BenthicNet, inspecting the official split revealed that 1,391 of 2,179 official test sites also appear in training or validation. We therefore kept the official training and validation splits, discarded all 32,193 shared-site test images and 32 images used during prompt development, and retained 8,312 site-disjoint point-annotated test images (100,639 points across 364 sites and 91 surveys). The validation set samples up to 4 images per site from BenthicNet validation (ensuring $\ge 30$ points per rare growth form class where available) to 1,000 images (995 after luminance filtering; 14,793 points across 231 sites). The primary benthic-cover test subset balances rare growth form classes from the 8,240 non-dark test-pool images (at most 40 images per rarest growth form class and 3 images per site, seed 20261014), yielding 728 BenthicNet images (8,054 points, 304 sites) covering all 30 growth form classes, plus all 18 ReefVitals test images (2,328 points, 5 scene units; 309 site/scene units total).

CoralVQA images shared with BenthicNet inherit BenthicNet splits, dropping 2,213 test images whose sites appear in training; the remaining 37 images are assigned by Seaview site prefix or deterministic site hashing (8:1:1). ReefVitals COTS videos are regrouped into 76 videos after detecting 206 shared sequences in the raw splits and hashed 8:1:1 (seed 20261014), then two sampling dates (2021-10-10 and 2021-10-13) are assigned to test so their linked ReefVitals expert points enter test (60/5/11 videos). NOAA patches are re-split 8:1:1 across 240 sites after finding 158 sites shared across the official split (188/22/30 sites). DeepFish follows its 19-habitat split (12/3/4), Coralscapes retains its official dive-site split, and ReefVitals coral disease photographs are split across 21 sampling dates (12/5/4, keeping the single 63-image date 2023-09-26 in training).

Automated pre-freeze audits verified zero image-ID or scene-unit overlap across splits, zero cross-split SHA-256 byte duplicates (all 87 exact duplicate groups stay within one split), zero cross-split perceptual-hash near-duplicates at Hamming distance $\le 6$ (7,073 within-split pairs detected; 19 pairs at distance 7--10 manually inspected as distinct low-texture frames), zero site overlap between NOAA and BenthicNet NOAA surveys, and 100\% schema and taxonomy validity across all frozen tasks.

\subsection{Benchmark curation challenges, shortcut mitigation and quality audits}\label{supp:curation}

Turning six heterogeneous marine collections into a unified, leakage-free evaluation suite exposed five recurring data and evaluation pitfalls that simple dataset concatenation would leave unresolved (Supplementary Table~2).

\paragraph{Cross-source semantic and taxonomic conflicts.}
Each upstream collection encodes benthic biology at a different level of specificity and under distinct annotation rules. Reconciling them required 108 explicit mapping entries reviewed against CATAMI v1.4 definitions so that ambiguous composites never receive over-specific labels (for example, Coralscapes \texttt{other coral bleached} mixes soft and stony corals and stops at \texttt{Biota > Cnidaria > Corals}). Project-specific extensions in BenthicNet (\texttt{Biota > Microalgae}, \texttt{Anthropogenic}, contradictory coordinates and rounded coordinate collisions) had to be resolved or dropped. Separating coral condition from morphology exposed further cross-source mismatches: BenthicNet dead-coral points predominantly represent turf-covered epilithic algal matrix and were therefore excluded from dead-coral health queries; ReefVitals COTS feeding scars were reclassified from \texttt{dead} to \texttt{predation} (training only); and 392 ReefVitals expert-annotated dead-coral points carried hard-substrate CATAMI codes, so they retained their substrate labels in benthic cover yet mapped to \texttt{Stony corals} with \texttt{dead} in coral health, alongside 19 points whose free-text extension tags (\texttt{other:dead} or typo \texttt{other:deaad}) overrode a healthy flag. In addition, 783 ReefVitals expert health points on non-stony corals (716 \texttt{Black \& Octocorals} and 67 \texttt{Hydrocorals}) were filtered out of \texttt{expert\_point} health queries so stony-coral health semantics stay uniform across sources.

\paragraph{Severe upstream split leakage and cross-source duplication.}
Auditing official splits revealed extensive scene overlap in three sources: 1,391 of 2,179 BenthicNet official test sites also appeared in training or validation (requiring removal of 32,193 leaked test images to isolate 364 unseen point-annotated test sites), 158 of 240 NOAA sites spanned multiple splits, and 206 ReefVitals COTS video sequences overlapped across raw splits. In addition, CoralVQA reuses Catlin Seaview survey photographs already present in BenthicNet, so aligning splits by Seaview site discarded 2,213 shared-site test images; NOAA sites were also cross-checked against BenthicNet NOAA surveys to verify zero overlap. For ReefVitals coral disease close-ups, splitting across 21 sampling dates rather than individual frames prevented burst-shot leakage and kept the single 63-image skeletal eroding band date (2023-09-26) in training so test and validation retained balanced disease shares. Hash audits at the first freeze covered 39,545 image files, a count above the 38,146 unique benchmark images because the audit predates the final freeze and some frames are stored more than once (for example, DeepFish frames kept for both localization and segmentation). These audits found zero cross-split SHA-256 duplicates and zero cross-split 64-bit perceptual-hash near-duplicates at Hamming distance $\le 6$. The coral disease photographs and expert-point images added at the final freeze were checked separately for exact duplicates and for sampling dates, videos or sites crossing splits.

\paragraph{Unusable imagery and noisy upstream QA filtering.}
Manual inspection revealed near-black survey frames (such as nocturnal frames) entering automated prompts; mean greyscale luminance filtering ($< 25$ on a 0--255 scale, preserving low-contrast sandy seabed scenes) removed 1,184 unusable images. Auditing all 16 question types in CoralVQA uncovered subjective prompts, pixel-derived colour labels, genus misspellings (\texttt{Orcbicella} for \textit{Orbicella}, \texttt{Porties} for \textit{Porites}), low growth-form agreement with underlying Seaview point annotations (35\% across 967 verifiable items; 16\% on branching corals) and direct target-genus leakage in seven prompts. Restricting CoralVQA to point-verified regional genus questions removed 6,001 unreliable or leaky items (2,065 non-genus, 3,099 without matching points, 830 unsupported and 7 answer-leaking). Elsewhere, DeepFish video-level habitat labels were excluded from habitat identification because single frames frequently omit the seafloor, and 19 ReefVitals disease candidate photographs (2 white-syndrome images with insufficient support and 17 coral-killing sponge images representing spatial competition rather than coral disease) were removed alongside EXIF orientation repair.

\paragraph{Class imbalance, prompt-format shortcuts and metric-inflation traps.}
Raw benthic imagery is strongly skewed towards macroalgae, soft substrate and healthy corals, creating two subtle evaluation shortcuts discovered through image-free baseline audits. First, in early task construction, \texttt{dead} corals occurred exclusively in bounding-box queries (62\% of box prompts), letting the question-only baseline reach 44\% accuracy by predicting \texttt{dead} on every box prompt; similarly, pooling ReefVitals disease close-ups with NOAA close-up patches would have truncated NOAA test counts to roughly 15 per class. Balancing coral states strictly within each prompt stratum (\texttt{point}, \texttt{box}, \texttt{patch} and \texttt{disease\_closeup}, with train-only \texttt{predation} scars and \texttt{expert\_point} strata separated) eliminated prompt-format shortcuts. Second, 300 NOAA test patches carry only the shallow path \texttt{Stony corals} without growth-form depth; scoring all coral health questions on CATAMI path accuracy let the question-only baseline reach 1.0 on NOAA patches and 0.81 overall, hiding true visual differences. Restricting $\mathrm{Acc}_{\mathrm{form}}$ strictly to references deeper than \texttt{Stony corals} ($n = 220$ in test, $n = 71$ in validation) restored metric discrimination. To counter long-tail dominance in benthic cover, we combined rare-growth-form-stratified test sampling (at most 40 images per rarest class and 3 images per site) with frozen macro-F1 sets (9 categories and 30 growth forms with $\ge 50$ points across $\ge 5$ datasets in the isolated test pool) fixed before any model run, and enforced conservative absence thresholds in organism occurrence ($\ge 50$ points with zero hits for point sources; $\le 25\%$ unlabelled pixels and no concealing coarse or ambiguous labels for dense masks).

\paragraph{Cross-model input parity and cryptographic freezing.}
To ensure fair comparison across heterogeneous open-weight and proprietary vision-language pipelines, all images are scaled identically to $\le 524{,}288$ RGB PNG pixels with 0--1,000 coordinates, automated prompt-parity tests confirm byte-identical tokenization between LLaMA-Factory training and vLLM inference, and all 72 frozen manifest, label-map, split, task and ablation files are locked under SHA-256 checksums with automated unit tests verifying zero leakage, taxonomy validity and reference-answer ceiling scores.

\begin{table}[ht]
\centering
\scriptsize
\setlength{\tabcolsep}{3pt}
\caption{Key curation challenges encountered in building Benthic-VLBench, resolutions implemented and verified audit outcomes.}\label{supp-tab:curation}
\begin{tabularx}{\textwidth}{>{\raggedright\arraybackslash}p{2.3cm} >{\raggedright\arraybackslash}X >{\raggedright\arraybackslash}X >{\raggedright\arraybackslash}p{3.0cm}}
\toprule
Challenge area & Issue observed & Resolution in Benthic-VLBench & Verified audit outcome \\
\midrule
Taxonomic \& semantic conflicts & Incompatible schemes (points, masks, boxes, VQA); non-v1.4 extensions; ambiguous tags; substrate-coded dead corals & 108 explicit mapping rules to deepest certain CATAMI v1.4 node; decouple 6 coral health states; exclude EAM/non-stony health points & 100\% valid CATAMI v1.4 paths; ambiguous labels block false-negative absence \\
Upstream split leakage & BenthicNet 1,391/2,179 test sites and NOAA 158/240 sites cross official splits; 206 COTS sequences cross raw splits; Seaview overlap with CoralVQA & Drop 32,193 leaked BenthicNet and 2,213 CoralVQA test images; re-split NOAA by site, COTS by video and disease by date & 0 cross-split sites, videos or dates; 0 cross-split SHA-256 or pHash ($\le 6$) pairs \\
Visual \& QA noise & Near-black frames; noisy CoralVQA colours/forms (35\% form agreement) and prompt leakage; off-bottom DeepFish frames & Mean greyscale $< 25$ filter; point-verify CoralVQA regional genus items; drop video-level habitat tags and EXIF-fix disease frames & 1,184 dark frames and 6,001 unreliable/leaky CoralVQA questions discarded \\
Class skew \& prompt shortcuts & Macroalgae/soft-substrate skew; box prompts 62\% dead (44\% image-free shortcut); 300 shallow NOAA patches inflate form acc to 0.81 & Per-class caps; rare-form test stratification; within-stratum state balancing; depth-restricted $\mathrm{Acc}_{\mathrm{form}}$ ($n = 220$ test) & All 30 growth forms covered; prompt shortcuts removed; frozen macro-F1 sets (9 / 30) \\
Input parity \& reproducibility & Variable resolutions, model-specific chat templates and silent split drift across variants & Uniform $\le 524{,}288$-px PNGs; 0--1,000 coords; automated LLaMA-Factory/vLLM token check; deterministic freeze & Byte-identical prompts across all 30 trained runs; 72 artefacts SHA-256 frozen \\
\bottomrule
\end{tabularx}
\end{table}

\section{Request templates and answer schemas}\label{supp:tasks}

All models receive a single user turn with the image followed by the prompt text, with no system prompt and no constrained decoding. Coordinates use integers normalized to 0--1,000, with $(0,0)$ at the top-left corner and $(1000,1000)$ at the bottom-right corner; bounding boxes follow $[x_1, y_1, x_2, y_2]$ ordered left to right. Benthic cover uses one request per image listing all scoreable points sorted by $y$, then $x$, numbered sequentially from 1. Questions from the other five tasks on the same image are shuffled deterministically and packed into grouped requests of at most four questions (mean 1.31 in training, 1.51 in validation and 1.39 in test), with the coordinate explanation stated once in the header. This packaging yields 42,526 training requests (19,648 benthic cover, 22,878 grouped), 1,311 validation requests (998, 313) and 2,166 test requests (746, 1,420).

To balance class frequencies and concentrate questions on shared images, each task caps common classes and retains all rare-class items, prioritizing images already selected by another task or supporting multiple tasks. Supplementary Table~3 lists the single-question templates, JSON answer schemas and question counts per split across all six tasks, and Supplementary Fig.~1 shows the full class distribution by source and split.

\begin{table}[ht]
\centering
\scriptsize
\setlength{\tabcolsep}{3pt}
\caption{Task prompt templates, JSON answer schemas and question counts across splits in Benthic-VLBench. In grouped requests, the coordinate explanation is hoisted to the request header and individual answers are keyed by question number (\texttt{\{"1": \{...\}, "2": \{...\}\}}). Inference prompts replace \texttt{label path} with \texttt{CATAMI label path} in benthic cover and coral identification.}\label{supp-tab:tasks}
\begin{tabularx}{\textwidth}{>{\raggedright\arraybackslash}p{2.1cm} >{\raggedright\arraybackslash}X >{\raggedright\arraybackslash}p{4.3cm} r}
\toprule
Task & Question prompt template & JSON answer schema & Questions (tr/va/te) \\
\midrule
Habitat identification & \texttt{Which CATAMI major group covers most of the seabed in this image? Choose a first-level Biota group, or hard or soft substrate.} & \texttt{\{"catami": "<CATAMI path>"\}} & 9,059/96/472 \\
Benthic cover & \texttt{Identify the seabed at each numbered point in this image. Points: 1: (x, y) ... Return one JSON object mapping every point number to its CATAMI label path.} & \texttt{\{"1": "<CATAMI path>", "2": ...\}} (1--200 points/image) & 19,648/998/746 (img.) \\
Organism occurrence & \texttt{Is there any CATAMI "<path>" in this image, including every class below it?} & \texttt{\{"present": true\}} or \texttt{\{"present": false\}} & 13,392/102/486 \\
Fauna detection (boxes / count) & \texttt{Find [or Count] every individual of CATAMI "<path>" in this image.} & \texttt{\{"count": n, "boxes": [[x1,y1,x2,y2], ...]\}} or \texttt{\{"count": n\}} & 1,451/60/301 \\
Coral health (box / point / close-up) & \texttt{Look at the coral [inside box / at point / close-up]. Give its CATAMI label and its condition (alive, bleached, dead, SEB, BrB or predation).} & \texttt{\{"catami": "<CATAMI path>", "state": "<state>"\}} & 5,150/181/570 \\
Coral identification & Original CoralVQA regional genus question + JSON instruction & \texttt{\{"genus": "<genus>", "catami": "<CATAMI path>"\}} & 984/35/144 \\
\midrule
Total & 2,166 test requests (746 benthic cover + 1,420 grouped) & Strictly parsed JSON; non-CATAMI paths scored as wrong & 49,684/1,472/2,719 \\
\bottomrule
\end{tabularx}
\end{table}

\subsection{Classes of the six tasks}\label{supp:task-classes}

\begin{figure}[ht]
\centering
\includegraphics[width=\textwidth]{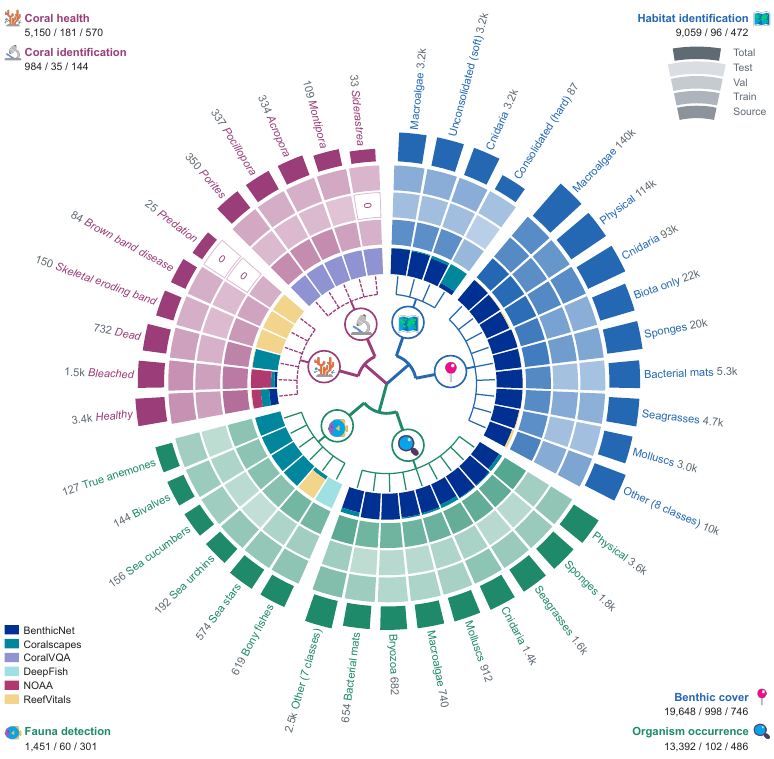}
\caption{Classes of the six tasks. Branches run from three monitoring themes to the six tasks and their classes. For each class, the rings show from inside out the share of each image source and the numbers in the training, validation and test splits (darker means more, log scale). The outer bar (log scale) and the number give the total over all splits. Benthic cover counts points and the other tasks count questions. The corners give the number of training, validation and test questions of each task. Italic names on dashed branches are coral states or genera, which are not CATAMI nodes. Biota only, points labelled no deeper than Biota. Smaller classes are merged as Other. A 0 marks a split without that class. Source data are provided as a Source Data file.}\label{supp-fig:task-classes}
\end{figure}
\clearpage

\subsection{Evaluation settings and prompts}\label{supp:settings}
Every model receives one user turn with the image first and the text after it, with no system prompt and no constrained decoding. The settings are those of main-text Fig.~2. Z1 and Z2 are used with zero-shot models only.

\paragraph{Baselines.} Both are built from the training split and never see the image, and neither predicts boxes. Random draws each answer field uniformly from the distinct training answers of the task (a coin flip for organism occurrence). Question only returns the most common training answer given what the question reveals: the queried class (organism occurrence), the queried class and question type (fauna detection), how the coral is marked (coral health) or the question wording (coral identification). Habitat identification and benthic cover reveal nothing, so it returns the most common training answer.

\paragraph{Z0 and BenthicSage.} The request alone. Questions on one image are grouped, up to four per request, and benthic cover points are asked in a separate request. It is the request used in training, except that ``label path'' reads ``CATAMI label path''. One test request:
\begin{Verbatim}[breaklines, breakautoindent=false, breaksymbolleft={}, fontsize=\scriptsize, frame=single, framesep=2mm]
Answer every numbered question about this image. Coordinates are normalized to 0–1000: (0,0) is the top-left corner and (1000,1000) is the bottom-right corner.
1. Is there any CATAMI "Biota > Sponges" in this image, including every class below it? Return JSON {"present": true} or {"present": false}.
2. Which CATAMI major group covers most of the seabed in this image? Choose a first-level Biota group, or hard or soft substrate. Return JSON {"catami": "<CATAMI label path>"}.
3. Look at the coral at point (746, 846). Give its CATAMI label and its condition (alive, bleached, dead, skeletal eroding band, brown band disease or predation). Return JSON {"catami": "<CATAMI label path>", "state": "<alive|bleached|dead|skeletal eroding band|brown band disease|predation>"}.
Return one JSON object that maps each question number to that question's JSON answer, for example {"1": {...}, "2": {...}}.
\end{Verbatim}

\paragraph{Z1.} A reference is placed before the Z0 request: the sentence below, followed by one section for each task asked in the request.
\begin{Verbatim}[breaklines, breakautoindent=false, breaksymbolleft={}, fontsize=\scriptsize, frame=single, framesep=2mm]
Reference for this request: the CATAMI label paths that the answers may use, written in full from the top.
\end{Verbatim}

The label lists hold 48 paths for benthic cover, 18 for habitat identification, 31 for organism occurrence, 6 for fauna detection and 17 for coral health, and 5 genera with 1 path for coral identification. The sections are:

\noindent\textit{Benthic cover}
\begin{Verbatim}[breaklines, breakautoindent=false, breaksymbolleft={}, fontsize=\scriptsize, frame=single, framesep=2mm]
Questions about numbered points: label each point with one of these CATAMI paths.
- Biota > Ascidians
- Biota > Ascidians > Unstalked
- Biota > Bacterial mats
- Biota > Bacterial mats > Cyanobacteria
- Biota > Bioturbation
- Biota > Brachiopods
- Biota > Bryozoa
- Biota > Cnidaria
- Biota > Cnidaria > Colonial anemones
- Biota > Cnidaria > Corals > Black & Octocorals > Encrusting
- Biota > Cnidaria > Corals > Black & Octocorals > Fan (2D)
- Biota > Cnidaria > Corals > Stony corals > Branching
- Biota > Cnidaria > Corals > Stony corals > Corymbose
- Biota > Cnidaria > Corals > Stony corals > Digitate
- Biota > Cnidaria > Corals > Stony corals > Encrusting
- Biota > Cnidaria > Corals > Stony corals > Foliose / plate
- Biota > Cnidaria > Corals > Stony corals > Massive
- Biota > Cnidaria > Corals > Stony corals > Solitary
- Biota > Cnidaria > Corals > Stony corals > Staghorn
- Biota > Cnidaria > Corals > Stony corals > Sub-massive
- Biota > Cnidaria > Hydrocorals
- Biota > Cnidaria > True anemones
- Biota > Crustacea
- Biota > Crustacea > Barnacles
- Biota > Echinoderms
- Biota > Fishes
- Biota > Jellies
- Biota > Macroalgae
- Biota > Macroalgae > Articulated calcareous
- Biota > Macroalgae > Encrusting
- Biota > Macroalgae > Erect coarse branching
- Biota > Macroalgae > Erect fine branching
- Biota > Macroalgae > Filamentous / filiform
- Biota > Macroalgae > Laminate
- Biota > Macroalgae > Large canopy-forming
- Biota > Molluscs
- Biota > Sea spiders
- Biota > Seagrasses
- Biota > Seagrasses > Elliptical leaves
- Biota > Seagrasses > Strap-like leaves
- Biota > Sponges
- Biota > Sponges > Crusts > Encrusting
- Biota > Sponges > Cup-likes
- Biota > Sponges > Erect forms
- Biota > Sponges > Massive forms
- Biota > Worms
- Physical > Substrate > Consolidated (hard)
- Physical > Substrate > Unconsolidated (soft)
\end{Verbatim}

\noindent\textit{Habitat identification}
\begin{Verbatim}[breaklines, breakautoindent=false, breaksymbolleft={}, fontsize=\scriptsize, frame=single, framesep=2mm]
Questions about the major group covering most of the seabed: answer with one of these CATAMI paths.
- Biota > Ascidians
- Biota > Bacterial mats
- Biota > Bioturbation
- Biota > Brachiopods
- Biota > Bryozoa
- Biota > Cnidaria
- Biota > Crustacea
- Biota > Echinoderms
- Biota > Fishes
- Biota > Jellies
- Biota > Macroalgae
- Biota > Molluscs
- Biota > Sea spiders
- Biota > Seagrasses
- Biota > Sponges
- Biota > Worms
- Physical > Substrate > Consolidated (hard)
- Physical > Substrate > Unconsolidated (soft)
\end{Verbatim}

\noindent\textit{Organism occurrence}
\begin{Verbatim}[breaklines, breakautoindent=false, breaksymbolleft={}, fontsize=\scriptsize, frame=single, framesep=2mm]
Questions asking whether a CATAMI class is present: these are the classes that may be asked about.
- Biota > Ascidians
- Biota > Bacterial mats
- Biota > Bioturbation
- Biota > Bryozoa
- Biota > Cnidaria
- Biota > Cnidaria > Corals
- Biota > Cnidaria > Corals > Stony corals
- Biota > Cnidaria > Corals > Stony corals > Branching
- Biota > Cnidaria > Corals > Stony corals > Massive
- Biota > Cnidaria > Corals > Stony corals > Tabulate
- Biota > Cnidaria > Hydrocorals
- Biota > Cnidaria > True anemones
- Biota > Crustacea
- Biota > Echinoderms
- Biota > Echinoderms > Sea cucumbers
- Biota > Echinoderms > Sea stars
- Biota > Echinoderms > Sea urchins
- Biota > Fishes
- Biota > Jellies
- Biota > Macroalgae
- Biota > Molluscs
- Biota > Molluscs > Bivalves
- Biota > Seagrasses
- Biota > Sponges
- Biota > Worms
- Physical > Substrate > Consolidated (hard)
- Physical > Substrate > Unconsolidated (soft)
- Physical > Substrate > Unconsolidated (soft) > Pebble / gravel
- Physical > Substrate > Unconsolidated (soft) > Pebble / gravel > Biologenic
- Physical > Substrate > Unconsolidated (soft) > Pebble / gravel > Biologenic > Coral rubble
- Physical > Substrate > Unconsolidated (soft) > Sand / mud (<2mm)
\end{Verbatim}

\noindent\textit{Fauna detection}
\begin{Verbatim}[breaklines, breakautoindent=false, breaksymbolleft={}, fontsize=\scriptsize, frame=single, framesep=2mm]
Questions asking to find or count individuals: these are the classes that may be asked about.
- Biota > Cnidaria > True anemones
- Biota > Echinoderms > Sea cucumbers
- Biota > Echinoderms > Sea stars
- Biota > Echinoderms > Sea urchins
- Biota > Fishes > Bony fishes
- Biota > Molluscs > Bivalves
\end{Verbatim}

\noindent\textit{Coral health}
\begin{Verbatim}[breaklines, breakautoindent=false, breaksymbolleft={}, fontsize=\scriptsize, frame=single, framesep=2mm]
Questions about one coral: give one of these CATAMI paths and one condition (alive, bleached, dead, skeletal eroding band, brown band disease, predation).
- Biota > Cnidaria > Corals
- Biota > Cnidaria > Corals > Stony corals
- Biota > Cnidaria > Corals > Stony corals > Bottlebrush
- Biota > Cnidaria > Corals > Stony corals > Branching
- Biota > Cnidaria > Corals > Stony corals > Columnar
- Biota > Cnidaria > Corals > Stony corals > Corymbose
- Biota > Cnidaria > Corals > Stony corals > Digitate
- Biota > Cnidaria > Corals > Stony corals > Encrusting
- Biota > Cnidaria > Corals > Stony corals > Foliose / plate
- Biota > Cnidaria > Corals > Stony corals > Massive
- Biota > Cnidaria > Corals > Stony corals > Solitary
- Biota > Cnidaria > Corals > Stony corals > Solitary > Attached
- Biota > Cnidaria > Corals > Stony corals > Solitary > Free-living
- Biota > Cnidaria > Corals > Stony corals > Solitary > Mushroom (Fungiidae)
- Biota > Cnidaria > Corals > Stony corals > Staghorn
- Biota > Cnidaria > Corals > Stony corals > Sub-massive
- Biota > Cnidaria > Corals > Stony corals > Tabulate
\end{Verbatim}

\noindent\textit{Coral identification}
\begin{Verbatim}[breaklines, breakautoindent=false, breaksymbolleft={}, fontsize=\scriptsize, frame=single, framesep=2mm]
Questions about the coral genus at a position: answer with one of these genera and CATAMI paths.
Genera: Acropora, Montipora, Pocillopora, Porites, Siderastrea
- Biota > Cnidaria > Corals > Stony corals
\end{Verbatim}

\paragraph{Z2.} As Z1, with one text-only example from the training split after each section. The example of a task is the same for every request and model.

\noindent\textit{Benthic cover}
\begin{Verbatim}[breaklines, breakautoindent=false, breaksymbolleft={}, fontsize=\scriptsize, frame=single, framesep=2mm]
Example without the image. Question: Identify the seabed at each numbered point in this image.
Coordinates are normalized to 0–1000: (0,0) is the top-left corner and (1000,1000) is the bottom-right corner.
Points:
1: (241, 327)
Return one JSON object that maps every point number to its CATAMI label path, with levels separated by " > ".
Answer: {"1": "Biota > Cnidaria > Corals > Black & Octocorals > Whip"}
\end{Verbatim}

\noindent\textit{Habitat identification}
\begin{Verbatim}[breaklines, breakautoindent=false, breaksymbolleft={}, fontsize=\scriptsize, frame=single, framesep=2mm]
Example without the image. Question: Which CATAMI major group covers most of the seabed in this image? Choose a first-level Biota group, or hard or soft substrate. Return JSON {"catami": "<CATAMI label path>"}.
Answer: {"catami": "Physical > Substrate > Unconsolidated (soft)"}
\end{Verbatim}

\noindent\textit{Organism occurrence}
\begin{Verbatim}[breaklines, breakautoindent=false, breaksymbolleft={}, fontsize=\scriptsize, frame=single, framesep=2mm]
Example without the image. Question: Is there any CATAMI "Physical > Substrate > Consolidated (hard)" in this image, including every class below it? Return JSON {"present": true} or {"present": false}.
Answer: {"present": true}
\end{Verbatim}

\noindent\textit{Fauna detection}
\begin{Verbatim}[breaklines, breakautoindent=false, breaksymbolleft={}, fontsize=\scriptsize, frame=single, framesep=2mm]
Example without the image. Question: Find every individual of CATAMI "Biota > Echinoderms > Sea urchins" in this image. Return JSON {"count": <n>, "boxes": [[x1, y1, x2, y2], ...]}, boxes ordered left to right; if there is none, return {"count": 0, "boxes": []}.
Answer: {"count": 0, "boxes": []}
\end{Verbatim}

\noindent\textit{Coral health}
\begin{Verbatim}[breaklines, breakautoindent=false, breaksymbolleft={}, fontsize=\scriptsize, frame=single, framesep=2mm]
Example without the image. Question: Look at the coral inside the box [534, 635, 635, 856]. Give its CATAMI label and its condition (alive, bleached, dead, skeletal eroding band, brown band disease or predation). Return JSON {"catami": "<CATAMI label path>", "state": "<alive|bleached|dead|skeletal eroding band|brown band disease|predation>"}.
Answer: {"catami": "Biota > Cnidaria > Corals > Stony corals > Branching", "state": "dead"}
\end{Verbatim}

\noindent\textit{Coral identification}
\begin{Verbatim}[breaklines, breakautoindent=false, breaksymbolleft={}, fontsize=\scriptsize, frame=single, framesep=2mm]
Example without the image. Question: What is the genus of the coral found at the center of the image? Return JSON {"genus": "<genus>", "catami": "<CATAMI label path>"}.
Answer: {"genus": "Porites", "catami": "Biota > Cnidaria > Corals > Stony corals"}
\end{Verbatim}

\section{Metric details}\label{supp:metrics}

All systems are scored from raw text outputs by the same deterministic program. Path comparisons match parsed CATAMI v1.4 nodes after case folding and whitespace normalization only, allowing an optional \texttt{CATAMI >} prefix and using no synonym table.

\subsection{Benthic cover scoring levels and frozen macro-F1 sets}\label{supp:point-metrics}

Evaluation levels for benthic cover are fixed solely from reference counts in the site-disjoint BenthicNet test pool (8,312 images) without inspecting any model predictions. The category cover level comprises 18 classes, the CATAMI major groups: the 16 first-level \texttt{Biota} classes plus \texttt{Physical > Substrate > Consolidated (hard)} and \texttt{Physical > Substrate > Unconsolidated (soft)}. The growth form level comprises 30 biological nodes, mostly growth forms (morphotypes), that each have at least 50 points across at least 5 datasets in the test pool, selecting the deepest mutually non-overlapping nodes and skipping colour and texture qualifiers (substrates are evaluated at the category cover level only): Ascidians (Unstalked); Bacterial mats (Cyanobacteria); Cnidaria (Colonial anemones, True anemones, Hydrocorals, Black \& Octocorals $>$ Encrusting, Black \& Octocorals $>$ Fan (2D), and ten Stony corals morphotypes: Branching, Corymbose, Digitate, Encrusting, Foliose / plate, Massive, Solitary, Staghorn, Sub-massive); Crustacea (Barnacles); Macroalgae (Articulated calcareous, Encrusting, Erect coarse branching, Erect fine branching, Filamentous / filiform, Laminate, Large canopy-forming); Seagrasses (Elliptical leaves, Strap-like leaves); and Sponges (Crusts $>$ Encrusting, Cup-likes, Erect forms, Massive forms).

For each image, the scorer extracts a single JSON object from the response (allowing code fences or surrounding text); multi-element JSON arrays fail parsing, and duplicate point keys with conflicting values are invalidated. Valid predicted paths deeper than the scoring level are projected upward to that level. Predictions that are coarser than the scoring level, \texttt{unknown}, missing, contradictory, unparsable or outside CATAMI v1.4 are mapped to an error class. Reference points labelled only to the category cover level are excluded from growth-form scoring. Accuracy is the fraction of evaluated points matching the reference class. Macro-F1 averages class F1 $= 2\mathrm{TP} / (N_{\mathrm{ref}} + N_{\mathrm{pred}})$ over frozen class sets meeting the $\ge 50$ points and $\ge 5$ datasets threshold in the full test pool: 9 category classes (Ascidians, Bacterial mats, Cnidaria, Crustacea, Macroalgae, Seagrasses, Sponges, hard substrate and soft substrate) and all 30 growth form classes. Points from non-set classes also contribute false positives or false negatives whenever confused with a set class; invalid paths count only as false negatives for the reference class.

\subsection{Scoring of the remaining five tasks}\label{supp:other-metrics}

Across all five grouped tasks, accuracy divides exact matches by total questions, and macro-F1 averages F1 over classes present in the reference split, with missing, unparsable or invalid predictions assigned to an error class (never counted as false positives for a valid class).

\paragraph{Habitat identification.} Predictions must match the reference dominant CATAMI major node exactly. Macro-F1 averages over the four test classes (soft substrate, Macroalgae, Cnidaria and hard substrate).

\paragraph{Organism occurrence.} Questions ask whether a CATAMI node or any of its descendants occurs in the image. For BenthicNet (point source), only categories are queried: presence requires $\ge 2$ points of that group, whereas absence requires $\ge 50$ annotated points on the image with zero points of that group. For Coralscapes (dense masks), presence propagates upward from any class covering $\ge 0.2\%$ of pixels to all ancestors through the category cover level; absence requires $\le 25\%$ unlabelled pixels and no coarser or ambiguous label that could conceal the queried node. Each queried class is balanced 1:1 between present and absent (at most 20 each in test, at most 3 questions per image). The scorer accepts JSON booleans or case-insensitive \texttt{yes}/\texttt{no}/\texttt{true}/\texttt{false}. Balanced accuracy averages present recall and absent recall; macro-F1 computes binary macro-F1 within each of the 30 test queries and averages equally across queries.

\paragraph{Fauna detection.} Questions with bounding-box ground truth (\texttt{boxes}, from Coralscapes, ReefVitals COTS frames and DeepFish segmentation frames) require both \texttt{count} and \texttt{boxes}; DeepFish localization frames (\texttt{count}) require \texttt{count} only. Localization F1 uses greedy one-to-one matching over all predicted-reference box pairs sorted by descending IoU, accepting matches with $\mathrm{IoU} \ge 0.5$ and discarding malformed boxes ($x_2 \le x_1$ or $y_2 \le y_1$). True positives, false positives and false negatives are summed globally across all \texttt{boxes} questions (including zero-animal frames, where any predicted box is a false positive) before computing $\mathrm{F1}_{\mathrm{loc}} = 2\mathrm{TP}/(2\mathrm{TP}+\mathrm{FP}+\mathrm{FN})$. Count MAE averages $|\hat{n} - n|$ across all \texttt{boxes} and \texttt{count} questions, falling back to box count if \texttt{count} is omitted on a \texttt{boxes} question and to 0 when unparsable, missing or negative.

\paragraph{Coral health and coral identification.} Coral health state macro-F1 averages over the five states present in test (healthy, bleached, dead, skeletal eroding band and brown band disease; predation appears in training only). Growth-form accuracy evaluates exact CATAMI path matching strictly on questions whose reference path extends deeper than \texttt{Biota > Cnidaria > Corals > Stony corals} ($n = 220$ in test, $n = 71$ in validation), preventing shallow patch questions from inflating path accuracy. Coral identification matches lowercased, trimmed genus names across five test genera for accuracy and macro-F1; its companion \texttt{catami} field is audited in path outcomes but excluded from headline scores because all five genera share \texttt{Stony corals}.

\subsection{Missing outputs, truncation and paired bootstrap statistics}\label{supp:stats}

When a grouped-request JSON object cannot be parsed, all questions in that request count as missing and enter every denominator as errors (count 0 and zero boxes for fauna detection). Responses truncated at \texttt{max\_tokens} are not excused: any valid JSON prefix that parses is scored normally, and the remainder is unparsable. Uncertainty intervals and two-sided $P$ values use $B = 10{,}000$ paired bootstrap resamples (seed 20261014) shared identically across all systems, resampling 309 site/scene units for benthic cover (304 BenthicNet sites plus 5 ReefVitals scene units) and 1,379 images for all grouped tasks. Confidence intervals take the 2.5th and 97.5th percentiles (ignoring undefined resamples); paired two-sided empirical $P$ values equal $\min(1, 2 \min(\#\{d^* \le 0\}+1, \#\{d^* \ge 0\}+1)/(B+1))$ and are Holm-adjusted within each comparison family.

\section{Training and inference settings}\label{supp:training}

\subsection{Shared training configuration and model-specific notes}\label{supp:train-config}

All four open-weight models are fine-tuned with one shared low-rank adaptation (LoRA) configuration without per-model hyperparameter tuning (Supplementary Table~4). Training runs in LLaMA-Factory (0.9.6.dev0, PyTorch 2.6.0+cu124, transformers 5.6.0, DeepSpeed 0.18.4, PEFT 0.18.1, flash-attn 2.7.4.post1) on NVIDIA H100 GPUs. Validation loss is logged every 330 steps on the 1,311-request validation split; the final checkpoint at step 3,987 is always evaluated without checkpoint selection on validation or test. Validation loss decreases or plateaus across all four runs (final three to four checkpoints within 0.0005; Supplementary Table~5).

Two model-specific settings preserve exact template parity. First, InternVL3.5-8B inserts a newline after the image placeholder in its chat template (\texttt{intern\_vl\_nosystem}), disables dynamic patch cropping (\texttt{crop\_to\_patches = false}) during both training and inference, and passes \texttt{tie\_word\_embeddings = false} to vLLM because its Hugging Face weights store untied embedding and output-head matrices. Second, Qwen3.8-27B trains across four H100 GPUs with DeepSpeed ZeRO-3 at the same global batch size of 32 (per-GPU batch 1, gradient accumulation 8); because one 24-hour Slurm job reached step 2,970, training resumed once from checkpoint-2640 to step 3,987. All 26 ablation runs (multi-task, data scaling, random seeds and leave-one-source-out) use the identical LoRA configuration.

\begin{table}[ht]
\centering
\scriptsize
\caption{Shared LoRA training and open-weight inference settings used across all BenthicSage models.}\label{supp-tab:hparams}
\begin{tabularx}{\textwidth}{>{\raggedright\arraybackslash}p{4.2cm} X}
\toprule
Parameter & Value \\
\midrule
Adaptation method & LoRA (\texttt{lora\_target = all}), rank $r = 16$, $\alpha = 32$, dropout $0.05$ \\
Trainable / frozen modules & Vision encoder and language layers adapted; multimodal projector frozen \\
Optimizer and schedule & AdamW ($\beta = (0.9, 0.999)$, $\epsilon = 10^{-8}$, weight decay $0$, grad clip $1.0$), peak LR $1 \times 10^{-4}$, cosine decay, warmup ratio $0.03$ \\
Schedule and precision & 3 epochs (3,987 steps on 42,526 training requests), global batch size 32, bf16, seed 42 \\
Context and image caps & Training \texttt{cutoff\_len} 10,240 (longest request $\approx 7{,}900$ tokens); \texttt{image\_max\_pixels} 524,288 \\
Reasoning mode & Disabled (\texttt{enable\_thinking = false}) during training and inference \\
Open-weight inference & vLLM 0.27.1 (PyTorch 2.13.0+cu130, transformers 5.15.0), merged bf16 weights, greedy decoding (\texttt{temperature = 0}, \texttt{seed = 42}), \texttt{max\_model\_len} 20,480, 32 concurrent threads \\
Output token budget & Benthic cover: $64 \times \text{points} + 256$; grouped tasks: $512 \times \text{questions} + 256$ \\
\bottomrule
\end{tabularx}
\end{table}

\begin{table}[ht]
\centering
\scriptsize
\setlength{\tabcolsep}{4pt}
\caption{Open-weight model repositories, training compute, final validation loss and test generation wall time on NVIDIA H100 GPUs.}\label{supp-tab:compute}
\begin{tabular}{l l c r r r r}
\toprule
Model & Hugging Face repository & Parallelism & GPUs & Train wall time & Val loss & Test gen. (s) \\
\midrule
Qwen3.5-4B & \texttt{Qwen/Qwen3.5-4B} & DDP & 2 & 7 h 58 min & 0.0513 & 144 \\
Qwen3.5-9B & \texttt{Qwen/Qwen3.5-9B} & DDP & 2 & 8 h 38 min & 0.0509 & 177 \\
InternVL3.5-8B & \texttt{OpenGVLab/InternVL3\_5-8B-HF} & DDP & 2 & 7 h 45 min & 0.0625 & 189 \\
Qwen3.8-27B & \texttt{Qwen/Qwen3.8-27B} & ZeRO-3 & 4 & 35 h 13 min & 0.0507 & 317 \\
\bottomrule
\end{tabular}
\end{table}

\subsection{Inference parity check and proprietary API settings}\label{supp:infer-api}

Before every trained-model inference run, an automated check encodes 20 validation requests through both the LLaMA-Factory training template and the served vLLM processor, aborting on any token mismatch. All four primary BenthicSage models and all 26 ablation models passed with byte-identical prompt token sequences (image token counts 64--529 for Qwen3.5 and Qwen3.8, fixed 256 for InternVL3.5-8B).

Three proprietary models were evaluated on 27 November 2026 via OpenRouter pinned strictly to their canonical upstream providers without fallbacks (\texttt{google-\allowbreak ai-\allowbreak studio}, \texttt{openai} and \texttt{anthropic}): Gemini 4 Hydrogen (\texttt{google/\allowbreak gemini-4-hydrogen-\allowbreak 20261112}), GPT-6.2 Sol (\texttt{openai/\allowbreak gpt-6.2-sol-\allowbreak 20261117}) and Claude Sonnet 5.5 (\texttt{anthropic/\allowbreak claude-sonnet-5.5-\allowbreak 20260928}). Each received verbatim Z0, Z1 and Z2 prompts and identical $\le 524{,}288$-pixel PNG images at 8 concurrent requests with \texttt{reasoning.effort = medium} and an 8,192-token reasoning allowance added to the open-weight answer budget. Only endpoint-supported sampling parameters were sent: Gemini 4 Hydrogen accepted \texttt{seed = 42} and \texttt{temperature = 0}; GPT-6.2 Sol accepted \texttt{seed = 42} only; Claude Sonnet 5.5 accepted neither parameter under reasoning mode and is therefore not seed-deterministic. Total API expenditure across all nine runs (2,166 requests each, zero dropped requests) was US\$172.44 (Supplementary Table~6). Under the identical \texttt{medium} effort setting, effective reasoning token usage differed sharply across providers: Gemini 4 Hydrogen used 1,417--2,134 reasoning tokens per request on average, GPT-6.2 Sol used 118--206, and Claude Sonnet 5.5 used near zero under its adaptive reasoning policy.

\begin{table}[ht]
\centering
\scriptsize
\setlength{\tabcolsep}{4pt}
\caption{Proprietary API cost, prompt and reasoning token usage, and length-truncated outputs across all 2,166 test requests per setting (Z0, Z1 and Z2).}\label{supp-tab:api-cost}
\begin{tabular}{l r r r r}
\toprule
Model (Z0 / Z1 / Z2) & Total cost (US\$) & Mean prompt tokens & Mean/median reasoning tokens & Truncated \\
\midrule
Gemini 4 Hydrogen & 40.94 / 32.54 / 30.95 & 1,312 / 1,727 / 1,841 & 2,134/1,586; 1,537/1,090; 1,417/1,038 & 6 / 1 / 0 \\
GPT-6.2 Sol & 9.22 / 10.51 / 10.77 & 579 / 1,029 / 1,138 & 206/138; 131/71; 118/70 & 0 / 0 / 0 \\
Claude Sonnet 5.5 & 10.84 / 13.08 / 13.59 & 693 / 1,353 / 1,511 & 2/0; 0/0; 0/0 & 0 / 0 / 0 \\
\bottomrule
\end{tabular}
\end{table}

\section{Supplementary experiments}\label{supp:experiments}

Three control checks verify that our request packaging, test-pool subsampling and minor test-prompt wording adjustment do not distort benchmark conclusions. First, evaluating grouped multi-question requests against single-question requests on the five grouped tasks (Supplementary Fig.~4c) yields nearly identical scores across both trained models and zero-shot Qwen3.5-9B. For trained Qwen3.5-4B and Qwen3.5-9B, grouped requests modestly lift organism occurrence (+0.037 and +0.039 balanced accuracy; +0.053 and +0.065 macro-F1) and stay within $\pm 0.018$ across habitat identification, fauna detection, coral health and coral identification. Second, evaluating trained Qwen3.5-4B and Qwen3.5-9B on the full site-disjoint BenthicNet test pool (8,240 non-dark images across 364 sites) yields higher category cover and growth-form accuracy than on the rare-class-balanced 728-image test subset (Supplementary Table~7), confirming that the primary test subset provides a conservative estimate of benthic cover performance. Third, reverting the inference phrase \texttt{CATAMI label path} back to the training phrase \texttt{label path} on the validation set shifts any metric by at most 0.042 across all four trained models (maximum shift $-0.042$ on InternVL3.5-8B coral health growth-form accuracy; all other shifts within $\pm 0.030$).

\begin{table}[ht]
\centering
\scriptsize
\setlength{\tabcolsep}{3pt}
\caption{Benthic cover performance on the rare-class-balanced BenthicNet test subset (728 images, 304 sites) versus the full site-disjoint BenthicNet test pool (8,240 images, 364 sites). Entries show subset / pool estimates with 95\% site-bootstrap confidence intervals (10,000 resamples) for the full pool.}\label{supp-tab:pool}
\begin{tabular}{l c c c c}
\toprule
Model & Category acc & Form acc & Category macro-F1 & Form macro-F1 \\
\midrule
BenthicSage (Qwen3.5-4B) & 0.80 / 0.86 (0.84--0.88) & 0.46 / 0.59 (0.54--0.64) & 0.52 / 0.54 (0.51--0.56) & 0.32 / 0.36 (0.31--0.38) \\
BenthicSage (Qwen3.5-9B) & 0.79 / 0.85 (0.83--0.87) & 0.48 / 0.58 (0.53--0.63) & 0.51 / 0.53 (0.49--0.55) & 0.32 / 0.34 (0.30--0.35) \\
\bottomrule
\end{tabular}
\end{table}

\subsection{Growth form classes of benthic cover}\label{supp:fine-classes}

Supplementary Fig.~2 expands main-text Fig.~6a to all 30 growth form classes of benthic cover ordered by training point count. Trained Qwen3.5-9B achieves the highest F1 of the three systems on 8 of 10 common and 5 of 10 mid-frequency morphotypes, whereas all three systems drop sharply on classes in the rarest tier; trained Qwen3.5-9B scores zero F1 on nine rare classes that each have fewer than 85 test points.

\begin{figure}[ht]
\centering
\includegraphics[width=\textwidth]{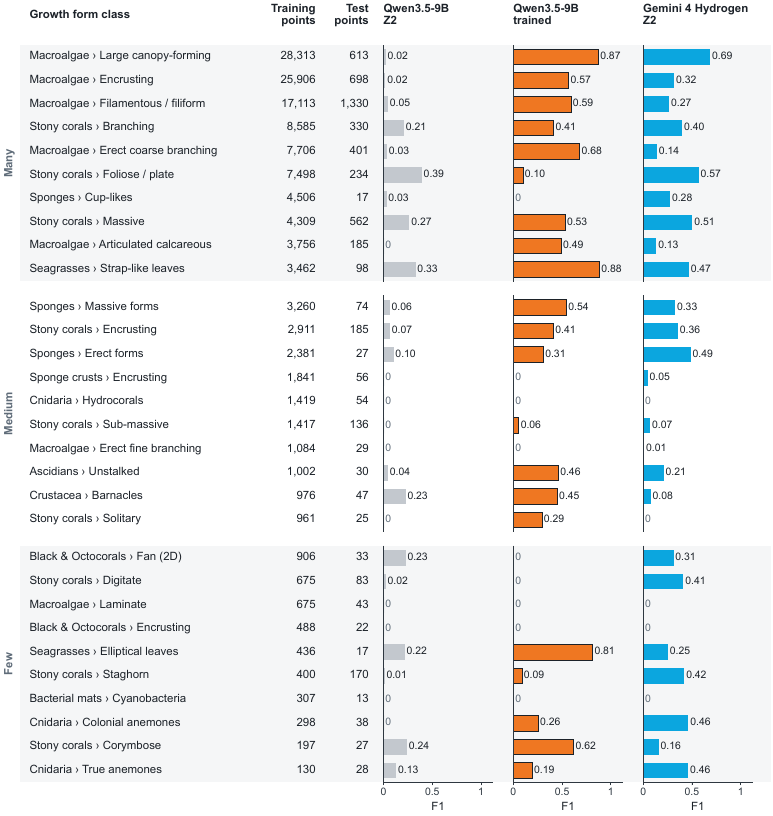}
\caption{Growth form classes of benthic cover. Test-set F1 of each of the 30 growth form classes for Qwen3.5-9B used zero-shot with the CATAMI label list and one text example (Z2), Qwen3.5-9B trained, and Gemini 4 Hydrogen Z2, with the number of training and test points per class. Classes are ordered by training points and divided into the three groups of ten used in main-text Fig.~6a. A value of 0 means that no test point of the class was labelled correctly. Source data are provided as a Source Data file.}\label{supp-fig:fine-classes}
\end{figure}

\subsection{Error breakdowns next to a proprietary model}\label{supp:error-comparison}

Supplementary Fig.~3 compares all four BenthicSage models with Gemini 4 Hydrogen Z2 across five error-breakdown axes. On organism occurrence (Supplementary Fig.~3a), every model scores higher on category queries than on finer taxonomic queries. On fauna detection stratified by animal count and box area (Supplementary Fig.~3b, c), Gemini 4 Hydrogen Z2 exceeds the four-model BenthicSage mean in every bin and matches or overlaps the strongest single BenthicSage model (Qwen3.5-4B). On coral identification (Supplementary Fig.~3d), accuracy declines from common \textit{Porites} to rarer genera such as \textit{Acropora} and \textit{Siderastrea}. On benthic cover (Supplementary Fig.~3e), all four BenthicSage models lead Gemini 4 Hydrogen Z2 on BenthicNet in both category cover and growth form, whereas growth-form accuracy on ReefVitals expert point annotations remains low for both BenthicSage (0.12--0.27) and Gemini 4 Hydrogen Z2 (0.28).

\begin{figure}[ht]
\centering
\includegraphics[width=\textwidth]{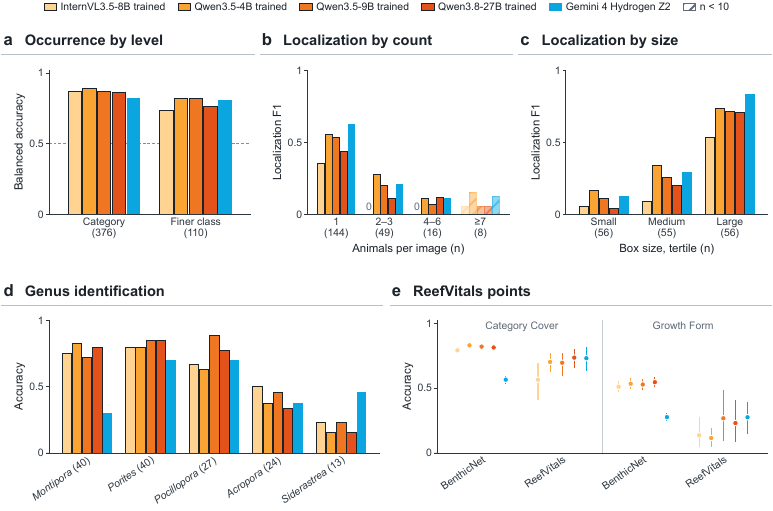}
\caption{Error breakdowns next to a proprietary model. The four trained BenthicSage models and Gemini 4 Hydrogen Z2. The inputs differ: Gemini 4 Hydrogen Z2 receives the CATAMI label list and one text example, which the trained models do not. \textbf{a}, Organism occurrence balanced accuracy for questions about a category versus a finer class; the dashed line marks chance (0.5). \textbf{b},\textbf{c}, Fauna detection localization F1 by number of reference animals per image (\textbf{b}) and by box size in tertiles of box area for the questions that ask for boxes (\textbf{c}); hatched bars have fewer than 10 questions. \textbf{d}, Coral identification accuracy per genus, with test questions in parentheses. \textbf{e}, Category cover and growth form accuracy on BenthicNet (728 images, 8,054 points) and on ReefVitals point annotations (18 images, 2,328 points), with 95\% bootstrap intervals from resampled images. Source data are provided as a Source Data file.}\label{supp-fig:error-comparison}
\end{figure}

\subsection{Multi-task training and robustness}\label{supp:robustness}

Supplementary Fig.~4 summarizes the multi-task ablation, multi-seed stability check and grouped-versus-single request control. Jointly training one Qwen3.5-4B model across all six tasks performs similarly to six separate single-task models on 13 of 14 paired metric comparisons (Holm-adjusted $P \ge 0.094$) and improves habitat identification accuracy (0.82 vs 0.78, Holm-adjusted $P = 0.014$; Supplementary Fig.~4a). Across three random seeds (42, 43 and 44), 12 of 14 test metrics vary by 0.03 or less, with larger spread only on coral identification macro-F1 (0.50--0.58, $n = 144$) and fauna detection count MAE (range 0.06; Supplementary Fig.~4b).

\begin{figure}[ht]
\centering
\includegraphics[width=\textwidth]{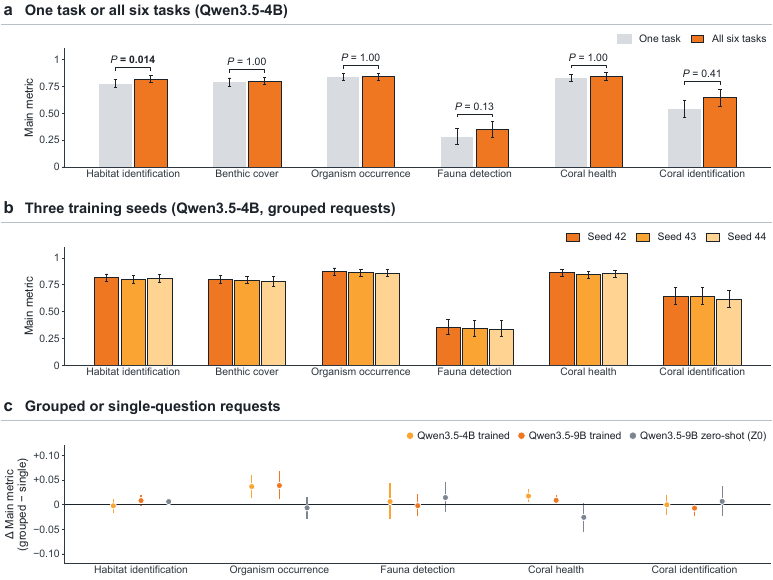}
\caption{Multi-task training and robustness. \textbf{a}, Main metric of Qwen3.5-4B trained on one task versus on all six tasks. Five tasks are evaluated with one question per request and benthic cover on the main test set. Two-sided paired bootstrap P values are Holm-adjusted across the 14 metric comparisons of this experiment. \textbf{b}, Main metric of Qwen3.5-4B trained with three random seeds (42, 43 and 44) under the standard grouped-request evaluation. \textbf{c}, Paired difference in main metric between grouped requests (all questions per image) and one question per request for two trained models and Qwen3.5-9B zero-shot (Z0); positive values favour grouped requests (benthic cover is excluded because multi-point images are not split into single-point requests). Error bars are 95\% intervals from 10,000 bootstrap resamples of sites or images as in main-text Fig.~3, paired in \textbf{c}. Source data are provided as a Source Data file.}\label{supp-fig:robustness}
\end{figure}

\subsection{Training without one source}\label{supp:source-transfer}

To test cross-source transfer, we retrained Qwen3.5-4B, Qwen3.5-9B and Qwen3.8-27B after removing Coralscapes, NOAA or DeepFish from both training and validation, and evaluated each held-out model on the omitted source's test questions (Supplementary Fig.~5). Across all 33 paired comparisons in the leave-one-source-out family, 22 drop significantly after Holm adjustment ($P \le 0.019$) and 11 remain similar. Removing Coralscapes lowers coral health state macro-F1 by 0.54--0.59, habitat identification accuracy by 0.24--0.30 and fauna detection localization F1 by 0.11--0.17 across all three models ($P \le 0.007$). Removing NOAA lowers NOAA coral health state macro-F1 by 0.38 (Qwen3.8-27B) to 0.66 (Qwen3.5-4B, $P \le 0.007$): without NOAA's healthy and bleached close-ups, the remaining close-up prompts in training come solely from ReefVitals coral disease photographs, causing models to predict disease states on NOAA patches. By contrast, removing DeepFish produces no significant loss in localization F1 ($P \ge 0.77$) and only one significant shift in count MAE (Qwen3.5-9B, $+0.12$, $P = 0.019$), because fish counting transfers from other underwater frames.

\begin{figure}[ht]
\centering
\includegraphics[width=\textwidth]{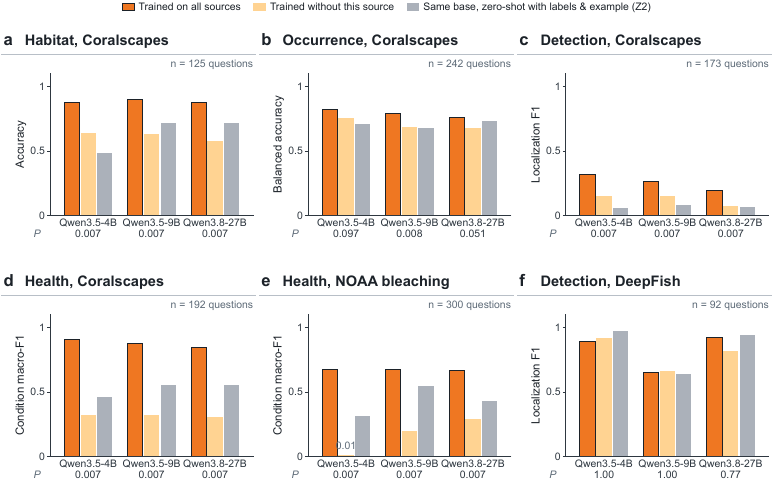}
\caption{Training without one source (\textbf{a}--\textbf{f}). Each panel shows the main-metric score on one held-out source's test questions for Qwen3.5-4B, Qwen3.5-9B and Qwen3.8-27B trained on all sources, trained without that source, and used zero-shot with the CATAMI label list and one text example (Z2). Two-sided paired bootstrap P values, from resampled images, compare models trained with and without the source for the 18 plotted main-metric comparisons and are Holm-adjusted across all 33 primary and secondary source-transfer comparisons ($P = 0.007$ marks the bootstrap resolution floor for 10,000 resamples across 33 comparisons). Source data are provided as a Source Data file.}\label{supp-fig:source-transfer}
\end{figure}

\section{Complete test scores and answer formats}\label{supp:breakdowns}

Supplementary Tables~8--10 report the complete test-set point estimates and 95\% bootstrap confidence intervals across all 14 metrics for the two image-free baselines, all seven models under Z0 and Z2, and the four BenthicSage models. Supplementary Table~11 reports JSON formatting validity, unparsable requests, unanswered questions and length-truncated outputs across the same systems.

Under plain prompting (Z0), open-weight models produce almost zero valid CATAMI paths on benthic cover (0.0--0.5\%). Qwen3.5-4B and Qwen3.5-9B frequently emit coordinate-keyed JSON arrays rather than numbered-key objects (687 and 715 unparsable benthic-cover images of 746), InternVL3.5-8B frequently refuses visual queries (226 unparsable grouped requests, 330 unanswered questions), and Qwen3.8-27B enters repetitive taxonomic loops until hitting the token cap (109 truncated outputs, 97 ending in repeated tokens). Proprietary models under Z0 parse cleanly on nearly all requests (0--6 unparsable images, 0--13 unanswered questions) yet generate non-CATAMI paths on 78--94\% of benthic cover points and 82--88\% of habitat queries. Adding the CATAMI list and text example (Z2) lifts valid benthic-cover paths to 80.7--99.2\% for open-weight models and 98.4--100\% for proprietary models, although Qwen3.5-4B and Qwen3.8-27B experience additional length truncations on dense multi-point requests. After training, all four BenthicSage models parse every grouped request with zero unanswered questions and achieve 98.5--100.0\% valid CATAMI paths on benthic cover.

\begin{table}[ht]
\centering
\scriptsize
\setlength{\tabcolsep}{2.2pt}
\caption{Complete test-set scores with 95\% bootstrap confidence intervals on seabed cover tasks (habitat identification and benthic cover; 10,000 resamples of images or sites).}\label{supp-tab:scores-cover}
\resizebox{\textwidth}{!}{\begin{tabular}{l c c c c c c}
\toprule
System & Habitat acc & Habitat F1 & Category acc & Category F1 & Form acc & Form F1 \\
\midrule
Random baseline & 0.25 (0.21--0.29) & 0.24 (0.20--0.27) & 0.17 (0.16--0.19) & 0.08 (0.08--0.09) & 0.01 (0.01--0.02) & 0.01 (0.01--0.01) \\
Question-only baseline & 0.32 (0.28--0.36) & 0.12 (0.11--0.13) & 0.38 (0.30--0.48) & 0.06 (0.05--0.07) & 0.00 (0.00--0.00) & 0.00 (0.00--0.00) \\
\midrule
InternVL3.5-8B (Z0) & 0.00 (0.00--0.01) & 0.00 (0.00--0.01) & 0.00 (0.00--0.00) & 0.00 (0.00--0.00) & 0.00 (0.00--0.00) & 0.00 (0.00--0.00) \\
Qwen3.5-4B (Z0) & 0.01 (0.00--0.02) & 0.01 (0.00--0.03) & 0.00 (0.00--0.00) & 0.00 (0.00--0.00) & 0.00 (0.00--0.00) & 0.00 (0.00--0.00) \\
Qwen3.5-9B (Z0) & 0.01 (0.00--0.01) & 0.03 (0.00--0.07) & 0.00 (0.00--0.00) & 0.00 (0.00--0.00) & 0.00 (0.00--0.00) & 0.00 (0.00--0.00) \\
Qwen3.8-27B (Z0) & 0.02 (0.01--0.03) & 0.05 (0.02--0.09) & 0.00 (0.00--0.01) & 0.00 (0.00--0.01) & 0.00 (0.00--0.00) & 0.00 (0.00--0.00) \\
Gemini 4 Hydrogen (Z0) & 0.16 (0.12--0.19) & 0.31 (0.25--0.37) & 0.17 (0.15--0.20) & 0.15 (0.12--0.18) & 0.09 (0.07--0.11) & 0.08 (0.06--0.10) \\
GPT-6.2 Sol (Z0) & 0.12 (0.10--0.16) & 0.27 (0.20--0.32) & 0.02 (0.01--0.03) & 0.06 (0.03--0.08) & 0.00 (0.00--0.00) & 0.00 (0.00--0.00) \\
Claude Sonnet 5.5 (Z0) & 0.10 (0.07--0.13) & 0.26 (0.19--0.31) & 0.05 (0.03--0.08) & 0.06 (0.03--0.08) & 0.04 (0.02--0.06) & 0.02 (0.01--0.04) \\
\midrule
InternVL3.5-8B (Z2) & 0.39 (0.35--0.44) & 0.33 (0.29--0.36) & 0.44 (0.37--0.49) & 0.18 (0.15--0.21) & 0.07 (0.04--0.09) & 0.03 (0.02--0.05) \\
Qwen3.5-4B (Z2) & 0.30 (0.26--0.35) & 0.27 (0.24--0.30) & 0.42 (0.37--0.47) & 0.24 (0.20--0.29) & 0.06 (0.04--0.07) & 0.06 (0.04--0.08) \\
Qwen3.5-9B (Z2) & 0.55 (0.51--0.60) & 0.46 (0.43--0.49) & 0.48 (0.43--0.53) & 0.31 (0.27--0.34) & 0.09 (0.06--0.13) & 0.09 (0.06--0.11) \\
Qwen3.8-27B (Z2) & 0.49 (0.44--0.53) & 0.42 (0.40--0.45) & 0.54 (0.48--0.60) & 0.31 (0.27--0.33) & 0.11 (0.08--0.13) & 0.08 (0.06--0.10) \\
Gemini 4 Hydrogen (Z2) & 0.57 (0.53--0.62) & 0.52 (0.49--0.56) & 0.60 (0.55--0.66) & 0.38 (0.35--0.41) & 0.28 (0.23--0.33) & 0.26 (0.21--0.31) \\
GPT-6.2 Sol (Z2) & 0.56 (0.52--0.61) & 0.51 (0.48--0.55) & 0.56 (0.51--0.61) & 0.39 (0.35--0.42) & 0.24 (0.20--0.28) & 0.25 (0.21--0.28) \\
Claude Sonnet 5.5 (Z2) & 0.62 (0.58--0.66) & 0.53 (0.50--0.57) & 0.56 (0.52--0.60) & 0.38 (0.34--0.40) & 0.20 (0.16--0.24) & 0.18 (0.14--0.21) \\
\midrule
BenthicSage (InternVL3.5-8B) & 0.79 (0.76--0.83) & 0.77 (0.71--0.82) & 0.74 (0.69--0.79) & 0.45 (0.40--0.49) & 0.44 (0.38--0.52) & 0.27 (0.24--0.29) \\
BenthicSage (Qwen3.5-4B) & 0.82 (0.78--0.85) & 0.82 (0.77--0.86) & 0.80 (0.77--0.83) & 0.52 (0.48--0.56) & 0.46 (0.39--0.54) & 0.32 (0.29--0.36) \\
BenthicSage (Qwen3.5-9B) & 0.82 (0.78--0.85) & 0.83 (0.79--0.87) & 0.79 (0.75--0.83) & 0.51 (0.47--0.54) & 0.48 (0.40--0.56) & 0.32 (0.29--0.35) \\
BenthicSage (Qwen3.8-27B) & 0.80 (0.77--0.84) & 0.81 (0.77--0.85) & 0.80 (0.77--0.82) & 0.48 (0.44--0.52) & 0.49 (0.41--0.57) & 0.32 (0.28--0.36) \\
\bottomrule
\end{tabular}}
\end{table}

\begin{table}[ht]
\centering
\scriptsize
\setlength{\tabcolsep}{4pt}
\caption{Complete test-set scores with 95\% bootstrap confidence intervals on occurrence and abundance tasks (organism occurrence and fauna detection; 10,000 image resamples). Lower count MAE is better ($\downarrow$).}\label{supp-tab:scores-occ}
\begin{tabularx}{\textwidth}{>{\raggedright\arraybackslash}X c c c c}
\toprule
System & Occurrence BAcc & Occurrence F1 & Fauna Loc. F1 & Fauna Count MAE ($\downarrow$) \\
\midrule
Random baseline & 0.48 (0.44--0.52) & 0.46 (0.38--0.52) & 0.00 (0.00--0.00) & 6.07 (5.53--6.63) \\
Question-only baseline & 0.50 (0.50--0.50) & 0.33 (0.28--0.42) & 0.00 (0.00--0.00) & 1.13 (0.91--1.38) \\
\midrule
InternVL3.5-8B (Z0) & 0.65 (0.61--0.69) & 0.62 (0.55--0.68) & 0.07 (0.03--0.11) & 1.05 (0.84--1.28) \\
Qwen3.5-4B (Z0) & 0.70 (0.66--0.74) & 0.66 (0.59--0.71) & 0.20 (0.14--0.27) & 0.97 (0.76--1.21) \\
Qwen3.5-9B (Z0) & 0.70 (0.66--0.73) & 0.62 (0.55--0.67) & 0.23 (0.16--0.29) & 0.97 (0.78--1.20) \\
Qwen3.8-27B (Z0) & 0.71 (0.68--0.75) & 0.64 (0.58--0.70) & 0.15 (0.09--0.21) & 0.94 (0.74--1.18) \\
Gemini 4 Hydrogen (Z0) & 0.83 (0.79--0.86) & 0.81 (0.75--0.85) & 0.38 (0.30--0.46) & 0.65 (0.50--0.83) \\
GPT-6.2 Sol (Z0) & 0.77 (0.73--0.81) & 0.74 (0.67--0.79) & 0.29 (0.22--0.37) & 0.77 (0.59--0.97) \\
Claude Sonnet 5.5 (Z0) & 0.78 (0.75--0.82) & 0.74 (0.68--0.79) & 0.20 (0.14--0.27) & 0.94 (0.76--1.15) \\
\midrule
InternVL3.5-8B (Z2) & 0.60 (0.57--0.64) & 0.45 (0.40--0.54) & 0.07 (0.04--0.12) & 1.11 (0.91--1.36) \\
Qwen3.5-4B (Z2) & 0.71 (0.68--0.75) & 0.60 (0.54--0.68) & 0.15 (0.10--0.21) & 1.02 (0.81--1.26) \\
Qwen3.5-9B (Z2) & 0.70 (0.67--0.74) & 0.59 (0.53--0.66) & 0.16 (0.10--0.22) & 1.07 (0.86--1.31) \\
Qwen3.8-27B (Z2) & 0.71 (0.67--0.74) & 0.63 (0.56--0.69) & 0.14 (0.09--0.21) & 0.97 (0.79--1.18) \\
Gemini 4 Hydrogen (Z2) & 0.82 (0.79--0.85) & 0.81 (0.75--0.85) & 0.36 (0.29--0.44) & 0.67 (0.52--0.85) \\
GPT-6.2 Sol (Z2) & 0.78 (0.74--0.81) & 0.72 (0.65--0.78) & 0.22 (0.16--0.29) & 0.82 (0.65--1.01) \\
Claude Sonnet 5.5 (Z2) & 0.77 (0.74--0.81) & 0.71 (0.64--0.76) & 0.22 (0.15--0.29) & 0.95 (0.77--1.16) \\
\midrule
BenthicSage (InternVL3.5-8B) & 0.84 (0.81--0.88) & 0.82 (0.76--0.85) & 0.18 (0.13--0.24) & 0.87 (0.67--1.10) \\
BenthicSage (Qwen3.5-4B) & 0.88 (0.84--0.91) & 0.87 (0.81--0.90) & 0.35 (0.28--0.43) & 0.58 (0.44--0.74) \\
BenthicSage (Qwen3.5-9B) & 0.86 (0.83--0.89) & 0.85 (0.79--0.88) & 0.30 (0.24--0.38) & 0.65 (0.51--0.82) \\
BenthicSage (Qwen3.8-27B) & 0.84 (0.80--0.88) & 0.83 (0.77--0.86) & 0.24 (0.18--0.31) & 0.62 (0.48--0.79) \\
\bottomrule
\end{tabularx}
\end{table}

\begin{table}[ht]
\centering
\scriptsize
\setlength{\tabcolsep}{4pt}
\caption{Complete test-set scores with 95\% bootstrap confidence intervals on coral status tasks (coral health and coral identification; 10,000 image resamples).}\label{supp-tab:scores-coral}
\begin{tabularx}{\textwidth}{>{\raggedright\arraybackslash}X c c c c}
\toprule
System & Health State F1 & Health Form acc & Coral ID acc & Coral ID F1 \\
\midrule
Random baseline & 0.14 (0.11--0.17) & 0.08 (0.04--0.12) & 0.18 (0.12--0.24) & 0.17 (0.11--0.22) \\
Question-only baseline & 0.26 (0.23--0.28) & 0.64 (0.57--0.71) & 0.27 (0.20--0.34) & 0.25 (0.17--0.32) \\
\midrule
InternVL3.5-8B (Z0) & 0.16 (0.13--0.19) & 0.00 (0.00--0.00) & 0.10 (0.06--0.16) & 0.10 (0.06--0.15) \\
Qwen3.5-4B (Z0) & 0.23 (0.19--0.26) & 0.01 (0.00--0.02) & 0.21 (0.14--0.28) & 0.16 (0.10--0.21) \\
Qwen3.5-9B (Z0) & 0.21 (0.18--0.24) & 0.00 (0.00--0.01) & 0.19 (0.13--0.25) & 0.14 (0.10--0.18) \\
Qwen3.8-27B (Z0) & 0.24 (0.21--0.27) & 0.03 (0.00--0.06) & 0.31 (0.23--0.39) & 0.18 (0.12--0.24) \\
Gemini 4 Hydrogen (Z0) & 0.48 (0.41--0.54) & 0.45 (0.38--0.52) & 0.44 (0.37--0.53) & 0.41 (0.32--0.50) \\
GPT-6.2 Sol (Z0) & 0.54 (0.48--0.60) & 0.02 (0.00--0.04) & 0.49 (0.41--0.57) & 0.47 (0.37--0.55) \\
Claude Sonnet 5.5 (Z0) & 0.38 (0.32--0.43) & 0.02 (0.00--0.05) & 0.40 (0.32--0.49) & 0.36 (0.27--0.45) \\
\midrule
InternVL3.5-8B (Z2) & 0.13 (0.11--0.15) & 0.50 (0.43--0.56) & 0.19 (0.12--0.26) & 0.13 (0.08--0.18) \\
Qwen3.5-4B (Z2) & 0.21 (0.17--0.25) & 0.52 (0.45--0.59) & 0.31 (0.23--0.38) & 0.19 (0.14--0.24) \\
Qwen3.5-9B (Z2) & 0.27 (0.24--0.30) & 0.73 (0.67--0.79) & 0.24 (0.17--0.31) & 0.16 (0.11--0.21) \\
Qwen3.8-27B (Z2) & 0.24 (0.21--0.27) & 0.68 (0.61--0.75) & 0.33 (0.25--0.41) & 0.22 (0.17--0.28) \\
Gemini 4 Hydrogen (Z2) & 0.51 (0.44--0.57) & 0.66 (0.60--0.72) & 0.51 (0.43--0.59) & 0.51 (0.41--0.59) \\
GPT-6.2 Sol (Z2) & 0.60 (0.53--0.65) & 0.68 (0.62--0.75) & 0.52 (0.44--0.60) & 0.53 (0.43--0.60) \\
Claude Sonnet 5.5 (Z2) & 0.36 (0.30--0.41) & 0.69 (0.63--0.75) & 0.47 (0.39--0.56) & 0.51 (0.42--0.58) \\
\midrule
BenthicSage (InternVL3.5-8B) & 0.82 (0.79--0.85) & 0.85 (0.79--0.89) & 0.66 (0.58--0.74) & 0.61 (0.51--0.69) \\
BenthicSage (Qwen3.5-4B) & 0.86 (0.83--0.89) & 0.87 (0.82--0.92) & 0.65 (0.57--0.73) & 0.56 (0.47--0.65) \\
BenthicSage (Qwen3.5-9B) & 0.85 (0.82--0.88) & 0.87 (0.82--0.92) & 0.70 (0.63--0.78) & 0.64 (0.54--0.72) \\
BenthicSage (Qwen3.8-27B) & 0.84 (0.80--0.87) & 0.85 (0.79--0.90) & 0.67 (0.60--0.75) & 0.58 (0.49--0.66) \\
\bottomrule
\end{tabularx}
\end{table}

\begin{table}[ht]
\centering
\scriptsize
\setlength{\tabcolsep}{5pt}
\caption{Answer-format validity and parsing failures across all 2,166 test requests (746 benthic cover images and 1,420 grouped requests containing 1,973 questions).}\label{supp-tab:format}
\begin{tabular}{l r r r r r}
\toprule
System & Valid cover pts & Unpars. cover img. & Unpars. grouped req. & Unanswered q. & Truncated \\
\midrule
InternVL3.5-8B (Z0) & 0.0\% & 67 & 226 & 330 & 1 \\
Qwen3.5-4B (Z0) & 0.0\% & 687 & 35 & 156 & 29 \\
Qwen3.5-9B (Z0) & 0.0\% & 715 & 14 & 32 & 16 \\
Qwen3.8-27B (Z0) & 0.5\% & 73 & 37 & 46 & 109 \\
Gemini 4 Hydrogen (Z0) & 21.7\% & 6 & 0 & 0 & 6 \\
GPT-6.2 Sol (Z0) & 8.0\% & 0 & 0 & 0 & 0 \\
Claude Sonnet 5.5 (Z0) & 6.1\% & 0 & 7 & 13 & 0 \\
\midrule
InternVL3.5-8B (Z2) & 99.2\% & 1 & 0 & 0 & 1 \\
Qwen3.5-4B (Z2) & 80.7\% & 147 & 11 & 190 & 158 \\
Qwen3.5-9B (Z2) & 91.3\% & 53 & 3 & 8 & 58 \\
Qwen3.8-27B (Z2) & 91.2\% & 158 & 29 & 44 & 205 \\
Gemini 4 Hydrogen (Z2) & 100.0\% & 0 & 0 & 0 & 0 \\
GPT-6.2 Sol (Z2) & 100.0\% & 0 & 0 & 0 & 0 \\
Claude Sonnet 5.5 (Z2) & 98.4\% & 1 & 0 & 0 & 0 \\
\midrule
BenthicSage (InternVL3.5-8B) & 98.5\% & 1 & 0 & 0 & 1 \\
BenthicSage (Qwen3.5-4B) & 99.9\% & 0 & 0 & 0 & 0 \\
BenthicSage (Qwen3.5-9B) & 100.0\% & 0 & 0 & 0 & 0 \\
BenthicSage (Qwen3.8-27B) & 100.0\% & 0 & 0 & 0 & 0 \\
\bottomrule
\end{tabular}
\end{table}